\documentclass[10pt,twocolumn,letterpaper]{article}

\PassOptionsToPackage{table}{xcolor}
\usepackage[pagenumbers]{cvpr}

\usepackage[T1]{fontenc}
\usepackage[british]{babel}

\usepackage{array}
\usepackage{tabularx}
\usepackage{multirow}
\usepackage{makecell}

\usepackage{microtype}
\usepackage{xspace}

\usepackage{tikz}
\usetikzlibrary{arrows.meta,positioning,calc,fit}

\graphicspath{{figures/}}

\newcommand{\model}{ExCellRep\xspace}

\usepackage{adjustbox}
\usepackage{multirow}

\definecolor{cvprblue}{rgb}{0.21,0.49,0.74}
\usepackage[
    pagebackref,
    breaklinks,
    colorlinks,
    allcolors=cvprblue
]{hyperref}

\newcommand{\ms}[2]{%
    \ensuremath{#1_{\scriptstyle\pm #2}}}
\newcommand{\bms}[2]{%
    \ensuremath{\mathbf{#1}_{\scriptstyle\pm #2}}}

\newlength{\supplementdbltextfloatsep}
\newcommand{\suppum}{\ensuremath{\mu\mathrm{m}}}
\newcommand{\suppInd}{\mathbf{1}}
\newcolumntype{Y}{>{\raggedright\arraybackslash}X}

\newif\ifsuppdraft
\suppdrafttrue
\definecolor{suppdraftcolor}{rgb}{0.55,0.19,0.04}

\newcommand{\suppFigure}[2][]{%
  \IfFileExists{#2}{\includegraphics[#1]{#2}}{%
    \fbox{\parbox[c][2.6cm][c]{0.92\linewidth}{\centering
      \textbf{Figure file to be supplied}\par\smallskip
      {\footnotesize\path{#2}}}}}}

\title{
ExCellRep: Explicit Cellular Representations
for Biologically Grounded Molecular Prediction
from Histology
}

\author{
Bangxu Tian \quad
Vinaya Gunasri \quad
Delmiro Fernandez-Reyes \quad
Petru Manescu\\
University College London\\
{
\{bangxu.tian.24, v.gunasri, delmiro.fernandez-reyes, p.manescu\}@ucl.ac.uk}
}
\hypersetup{
    pdftitle={ExCellRep: Explicit Cellular Representations for Biologically Grounded Molecular Prediction from Histology},
    pdfauthor={}
}

\makeatletter
\patchcmd{\@maketitle}
  {\vspace*{24pt}}
  {\vspace*{8pt}}
  {}{}

\patchcmd{\@maketitle}
  {\vspace*{12pt}}
  {\vspace*{0pt}}
  {}{}

\patchcmd{\@maketitle}
  {\vskip .375in}
  {\vskip 0pt}
  {}{\PackageWarning{arxiv}{Title spacing patch failed}}
  
\makeatother

\begin{document}
\maketitle

\begin{abstract}
Molecular biomarkers such as microsatellite instability (MSI) and somatic mutations in BRAF and KRAS guide treatment in colorectal cancer. Predicting them from routine H\&E slides could offer a faster, low-cost alternative to molecular testing. State of the art approaches rely on high-dimensional visual embeddings, obscuring which cellular and spatial properties drive their decisions. We ask whether such embeddings are necessary at the prediction stage. We introduce ExCellRep, which predicts molecular status from explicit cellular micro environments. Each nucleus is described by named attributes: its type, size, local cellular composition, tissue compartment, and distance to the tumour boundary. Nuclei are connected by contour-aware edges encoding physical proximity, and a hierarchical graph neural network aggregates these local cell graphs into whole-slide predictions. We use pretrained vision models for upstream measurement tools such as cell and tissue detection; no latent image embedding enters the molecular biomarker predictor. ExCellRep achieves MSI AUROCs of 0.906, 0.824, and 0.850 on TCGA-COAD, CPTAC-COAD, and SurGen, performing on par with pathology foundation-model baselines and attaining the highest AUROC on CPTAC-COAD. The same representation remains competitive for BRAF V600E and KRAS mutation prediction. Explicit inputs enable targeted interrogation through graph edits. Matched cell-type deletion produces contrasting control-adjusted responses, while composition-preserving identity swaps demonstrate sensitivity to cellular arrangement. These findings support explicit cellular representations as a competitive basis for molecular prediction with directly testable input dependencies. Our code is publicly available.\footnote{\url{https://github.com/Abang111/ExCellRep}}

\end{abstract}

\section{Introduction}
\label{sec:intro}

Molecular biomarkers guide treatment decisions in colorectal cancer (CRC). Microsatellite instability (MSI), arising from defective DNA mismatch repair, identifies patients likely to benefit from immune checkpoint blockade and informs Lynch syndrome screening~\cite{andre2020pembrolizumab,umar2004revised}, while BRAF V600E and KRAS mutation status determine eligibility for targeted and anti-EGFR therapies~\cite{cremolini2026metastatic}. Their assessment, however, requires immunohistochemistry or molecular testing that is costly, slow, and not universally available. Predicting these biomarkers directly from routine haematoxylin and eosin (H\&E) whole-slide images (WSIs), offers a faster, low-cost alternative for pre-screening~\cite{kather2019deep,echle2020clinical,wagner2023transformer}.
Such current computational pathology pipelines tile each WSI into image patches, encode them, usually with foundation models pretrained on large-scale histology data~\cite{chen2024towards,lu2024visual,zimmermann2024virchow2}, and aggregate the resulting embeddings into a slide-level prediction through multiple-instance learning (MIL)~\cite{ilse2018attention,lu2021data,shao2021transmil}.

Yet what these models base their predictions on remains largely opaque. Cellular morphology, composition, and tissue architecture are entangled within latent embeddings, and attention or attribution maps can localise informative regions without revealing which cellular characteristics within them drive the prediction. This matters because predictive evidence may reflect genuine biology or confounding factors~\cite{dawood2026confounding}, and the two are difficult to separate when the model's inputs are themselves uninterpretable.

% However, it remains unclear what these models base their predictions on. Each patch embedding mixes cellular morphology, composition, and tissue architecture into a single high-dimensional vector in which they cannot be separated. Attention and attribution maps can indicate where a model attends, but not which properties within those regions determine its output. This limitation is important, as histology-based predictors may exploit confounding factors rather than biologically meaningful signal~\cite{dawood2026confounding}, and distinguishing them is difficult when predictions are built on latent embeddings.  

Many of the histological phenotypes associated with these biomarkers can be described in terms of named cellular properties. MSI, for instance, is characterized by lymphocytic infiltration and mucinous differentiation~\cite{greenson2003phenotype,jenkins2007pathology}, phenotypes defined by which cell types are present and how they are spatially arranged. Cell type alone is therefore insufficient: a lymphocyte infiltrating tumour epithelium and one residing in distant stroma are of the same type, yet occupy biologically distinct microenvironments. Such phenotypes are difficult to assess consistently by eye, and summarising them into a few slide-level scores discards much of their predictive signal. Cell graphs, in which nuclei form nodes and spatial proximity defines edges, offer a way to learn from these configurations directly~\cite{gunduz2004cell,zhou2019cgcnet}, combining the expressiveness of learned models with inputs that remain biologically meaningful.

%Existing approaches, however, achieve only one of these two goals. Graph-based methods learn from spatial structure, but describe their nodes with latent features: cell- and tissue-graph networks typically use learned visual descriptors~\cite{zhou2019cgcnet,pati2022hierarchical}, while patch-level graphs connect image regions represented by pretrained embeddings~\cite{chan2023histopathology,li2024dynamic,zhang2024tpcgnn}. The connections between nodes are interpretable, but what each node represents is not. Conversely, explicit-feature methods quantify named pathological or cellular properties, but summarize them into slide-level statistics before prediction~\cite{baumann2025msai,liang2026spatial,zamanitajeddin2024social}, discarding the individual cellular configurations that define a microenvironment. What is missing is a representation that is explicit at the level of individual nuclei and preserved through to prediction, allowing a model to learn from cellular configurations while every input retains a clear biological meaning.

Previous work has explored both learned and explicit representations of tissue organization. Cell-graph methods include approaches using nuclear morphology and appearance descriptors~\cite{zhou2019cgcnet}, while hierarchical and patch-level graphs incorporate learned visual features~\cite{chan2023histopathology,li2024dynamic,pati2022hierarchical,zhang2024tpcgnn}. Explicit-feature approaches also quantify pathological properties or summarize cellular networks into slide-level statistics~\cite{baumann2025msai,liang2026spatial,zamanitajeddin2024social}, and interpretable tissue-region graphs have recently been proposed~\cite{weers2026pixels}. Building on these directions, we investigate whether a nucleus-resolved representation combining cellular identity, local composition, tissue context, and physical proximity can support competitive molecular prediction across cohorts. Retaining these named measurements at individual nuclei also enables targeted perturbations of cellular identity and arrangement to interrogate model behavior.

We introduce \model, a framework that predicts molecular status from explicit cellular representations. Each nucleus is described by named attributes: its predicted type, size, local cellular density and composition, tissue compartment, and distance to the tumour boundary. Contour-aware edges encode physical proximity, cell-type pairs, and cross-compartment relations, and a hierarchical graph neural network aggregates these local cell graphs into whole-slide predictions. Since every input corresponds to a specific histological property, hypotheses about what drives a prediction can be tested directly by editing the cellular graph.

Our contributions are threefold. \textbf{(i) Explicit cellular representations for molecular prediction:} we introduce a nucleus-resolved, tissue-aware representation that retains cellular type, local composition, and physical spatial relationships up to whole-slide aggregation, without latent visual embeddings at the prediction stage. \textbf{(ii) Evaluation across biomarkers and cohorts:} experiments on MSI, BRAF V600E, and KRAS demonstrate competitive MSI discrimination against strong visual baselines on two external cohorts, with biomarker-dependent performance. \textbf{(iii) Controlled interrogation of model behaviour:} reciprocal region removal, matched cell-type deletion, and composition-preserving identity swaps quantify predictive responses to selected regions and cellular configurations.

% \textbf{(ii) Evidence that latent embeddings are not required:} in a benchmark of twelve methods across three biomarkers and three cohorts, we show that explicit cellular representations perform on par with pathology foundation-model pipelines, including on two independent external cohorts. 

\section{Related Work}
\label{sec:related}

\paragraph{Molecular prediction from H\&E.}
MSI prediction from H\&E was first demonstrated by Kather \etal~\cite{kather2019deep} and subsequently validated at scale across independent CRC cohorts~\cite{echle2020clinical}. Later work extended prediction to driver mutations including BRAF and KRAS, using iterative patch selection~\cite{bilal2021development} or transformer-based aggregation of patch features~\cite{wagner2023transformer}. Beyond attention-based MIL~\cite{ilse2018attention}, aggregation strategies include clustering-constrained attention~\cite{lu2021data} and transformers that model correlations between instances~\cite{shao2021transmil}, while foundation models such as UNI, CONCH, and Virchow2 now provide the patch representations on which most recent pipelines build~\cite{chen2024towards,lu2024visual,zimmermann2024virchow2}. Our baselines span these approaches, enabling comparison against both task-specific and foundation-model pipelines.

\paragraph{Graph representations in computational pathology.}
Cell graphs were introduced to model nuclei and their spatial neighbourhoods~\cite{gunduz2004cell}.Subsequent graph convolutional approaches combined explicit nuclear morphology and appearance descriptors with spatial information for cancer grading~\cite{zhou2019cgcnet}. HACT-Net extends this to a hierarchy linking cell and tissue graphs~\cite{pati2022hierarchical}, while HEAT and WiKG operate on patch-level graphs, modelling heterogeneous node types and dynamically learned relations between image regions, respectively~\cite{chan2023histopathology,li2024dynamic}. For molecular prediction, graph networks have been applied to MSI and mutation status at both patch and cell level, including spatially aware and multi-level hierarchical designs~\cite{shen2022graph,ding2022spatially,zhang2024tpcgnn,dawood2026confounding}. \model\ shares this graph-based perspective, but differs in what the graph encodes: each node is described entirely by explicit cellular and tissue attributes rather than learned visual features.

\paragraph{Explicit histological features.}
A complementary line of work predicts from interpretable measurements. MSAI-Path quantifies established pathological features and combines them with clinical variables in tabular predictors~\cite{baumann2025msai}. PathPrism derives spatial biomarkers, including tissue composition and architectural descriptors, from semantic tissue maps~\cite{liang2026spatial}. Social network analysis summarises cell-graph topology into network statistics~\cite{zamanitajeddin2024social}, and tissue-boundary-aligned graphs with interpretable node features have been explored for whole-slide analysis~\cite{weers2026pixels}. \model\ shares their emphasis on explicit features, but retains them at the level of individual nuclei through to prediction.

\paragraph{Testing predictive evidence.}
Explicit inputs alone do not guarantee faithful explanations. Jaume \etal~\cite{jaume2021quantifying} evaluated graph explainers in pathology through the class separability of biologically meaningful concepts. We move from attribution to intervention, testing predictive evidence through reciprocal region removal against a foundation-model baseline, matched cell-type removal, and composition-preserving spatial counterfactuals.
\section{Methods}
\label{sec:method}
\label{ch:methods}

\begin{figure*}[t]
\centering
\includegraphics[width=0.95\textwidth]{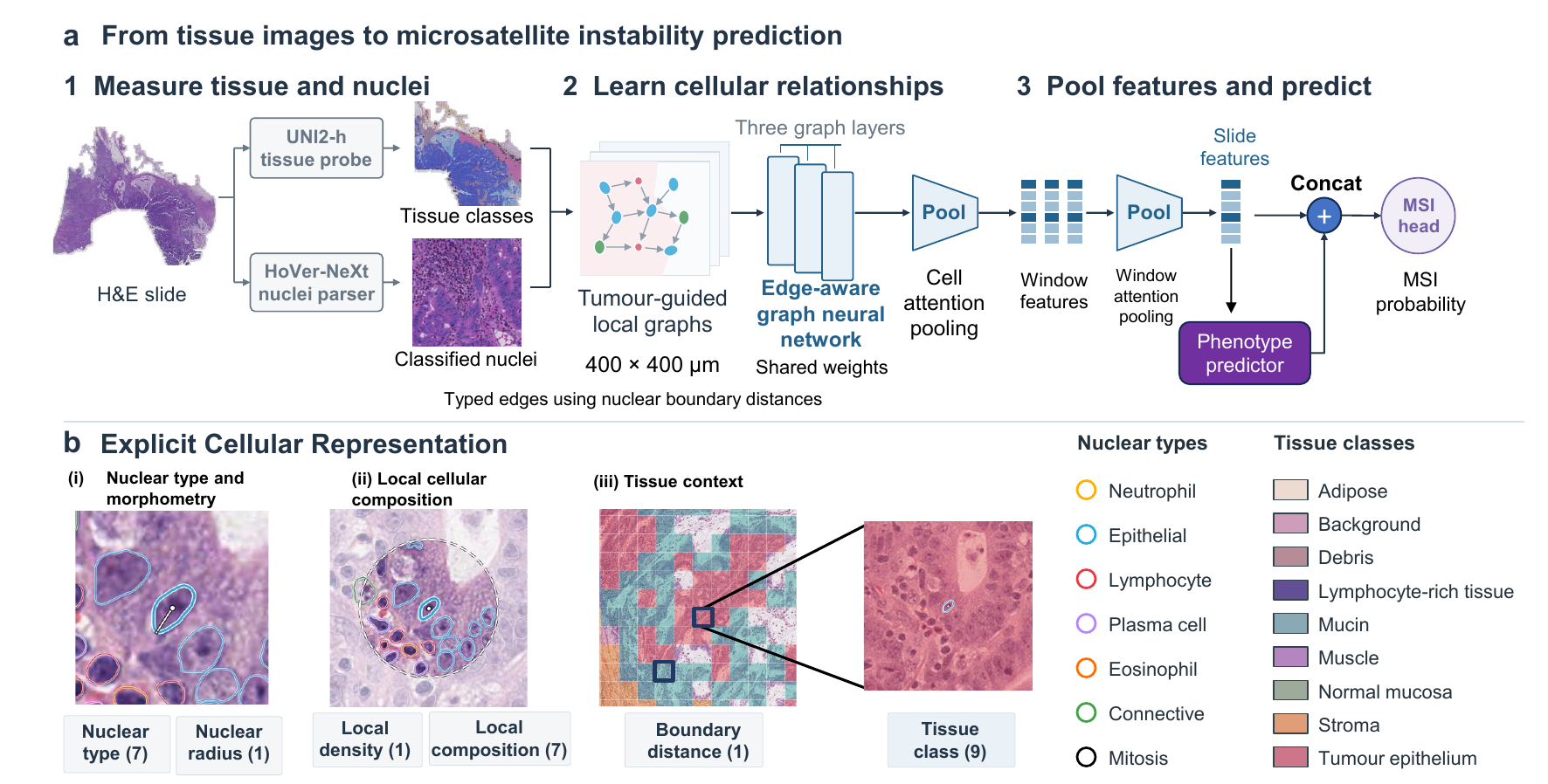}

\caption{\textbf{Overview of \model.} \textbf{(a) Prediction framework.} Pretrained vision models extract classified nuclei and tissue compartments from H\&E slides. Tumour-guided local graphs encode cellular relationships through contour-aware, typed spatial edges. Edge-aware message passing and hierarchical attention pooling produce slide-level representations, which are combined with predicted histological phenotypes for MSI classification. No latent visual embeddings enter the predictive graph; measured phenotype targets are used only during training. \textbf{(b) Explicit cellular representation.} Each nucleus is described by 26 features spanning three groups: \textbf{(i)} nuclear type and morphometry, including predicted class and radius; \textbf{(ii)} local cellular density and composition within a $25\,\mu$m neighbourhood; and \textbf{(iii)} tissue-compartment membership and signed distance to the processed tumour-region boundary. Graph layouts are schematic.}

\label{fig:overview}
\end{figure*}

\model\ builds its predictive representation from explicit cellular attributes and physical spatial relationships. As illustrated in Fig \ref{fig:overview}, we first extract spatially registered nuclear instances and tissue compartments from H\&E whole-slide images using pretrained vision models. Each nucleus is represented by its predicted type, size, local cellular composition, and tissue context, while physically defined, typed edges encode spatial relationships between nuclei. An edge-aware graph network learns representations of these local microenvironments, which are hierarchically aggregated for whole-slide molecular prediction. The molecular predictor receives the extracted nuclear
and tissue attributes and their spatial relationships; the pretrained image embeddings used to obtain these measurements are not passed to it.

\subsection{Explicit Cellular Representation}
\label{sec:methods-representation}

We construct a nucleus-resolved representation that separates visual measurement from molecular prediction. Given an H\&E whole-slide image (WSI), we extract two spatially registered descriptions: a tissue-compartment map and individual nuclear instances. For tissue classification, a linear probe trained on frozen UNI2-h features~\cite{chen2024towards,mahmoodlab2025uni2} assigns approximately $112\,\mu$m patches to nine categories, including tumour epithelium, normal mucosa, stroma, and mucin. The probe is trained on
NCT-CRC-HE-100K~\cite{kather2019predicting}, independently of molecular labels. HoVer-NeXt~\cite{baumann2024hovernext} provides nuclear contours, centroids, and seven predicted nuclear classes. Each nucleus inherits the tissue label at its spatial location, with coordinates converted to physical units using slide-specific resolution metadata. Both upstream models are fixed during molecular prediction, and their latent image embeddings are excluded from the predictive graph.

% \begin{figure*}[t]
% \centering
% \includegraphics[width=0.8\textwidth]{figures/polished/Figure2.pdf}
% \caption{
% \textbf{Anatomy of an explicit cellular representation.}
% \textbf{(a) Nuclear identity and morphometry:}
% predicted nuclear classes and instance contours, with
% nuclear size measured as the maximum centroid-to-contour
% distance.
% \textbf{(b) Local cellular composition:}
% a $25\,\mu$m centroid neighbourhood defines the local
% nuclear count and the proportions of seven nuclear
% classes, including the central nucleus.
% \textbf{(c) Tissue context:}
% a spatially registered nine-class tissue map provides
% compartment membership, while boundary distance is
% defined relative to the processed tumour-region mask, where colored in dark blue.
% Together, the six feature groups form a
% 26-dimensional explicit node representation.
% Colours indicate predicted nuclear and tissue classes.
% }
% \label{fig:explicit-cellular-representation}
% \end{figure*}

Rather than encoding nuclei as latent visual descriptors,
we represent each nucleus through six named attributes in three groups:
\begin{equation}
\begin{aligned}
\mathbf{x}_i = [&\mathbf{e}(c_i),\ r_i,\
\log(1+n_i^{25}),\\
&\boldsymbol{\pi}_i^{25},\
\mathbf{e}(t_i),\ b_i]
\in\mathbb{R}^{26},
\end{aligned}
\label{eq:node-input}
\end{equation}
where $\mathbf{e}(c_i)\in\mathbb{R}^{7}$ and
$\mathbf{e}(t_i)\in\mathbb{R}^{9}$ are one-hot encodings
of the predicted nuclear class and tissue compartment.
The scalar $r_i$ is the maximum distance from the nuclear centroid to its extracted contour, measured in micrometres. Local cellular context is encoded by the log-transformed nuclear count $n_i^{25}$ and seven-dimensional class-composition vector $\boldsymbol{\pi}_i^{25}$, computed within a biologically motivated $25\,\mu$m radius around each nuclear centroid~\cite{el2023nipmap,meyer2026spatialproteomics}, including the central nucleus. These statistics are calculated before window partitioning and nuclear subsampling. Finally, $b_i$ denotes the signed distance to the processed tumour-region boundary in millimetres, negative inside the region. Together, these attributes explicitly encode predicted nuclear type, size, local cellular composition, and tissue context before graph aggregation.

\subsection{Tissue-Aware Spatial Graph Construction}
\label{sec:methods-graph}

We construct local cellular graphs that preserve physical
proximity and tissue context without collapsing individual
nuclei into slide-level statistics. To focus on
tumour-associated microenvironments, we apply morphological closing and hole filling to the predicted tumour-region map. Nuclei within the resulting mask are partitioned into
non-overlapping $400\times400\,\mu$m windows, each defining a graph $G_w=(V_w,E_w)$. Windows containing fewer than 40 nuclei are discarded, and those exceeding 1,200 nuclei are subsampled. We retain at most 400 windows per slide, prioritising the most cell-dense regions. These windows contain 85.3\% of the nuclei in eligible windows, averaged across slides. The processed tumour mask determines region selection, while the original tissue-compartment labels are preserved, retaining stromal and other tissue contexts within the selected regions.

We construct contour-aware spatial neighbourhoods, using distances between segmented nuclear boundaries to filter candidate edges and encode spatial relationships. To limit candidate connectivity, each nucleus proposes directed edges to up to 12 nearest neighbours by centroid distance. We combine this neighbour cap with a physical distance cutoff~\cite{su2025single}, retaining an edge only if the minimum distance between sampled nuclear contours is at most $40\,\mu$m. This two-stage construction bounds graph connectivity while preserving physically defined separation between neighbouring nuclei. For each directed edge
$i\rightarrow j$, we define a 26-dimensional relation
representation:
\begin{equation}
\begin{aligned}
\mathbf{a}_{ij} = [&\boldsymbol{\rho}(d_{ij}),
\ d_{ij}/40,\\
&\mathbb{1}[t_i\neq t_j],
\ \mathbf{E}_{c_i,c_j}]
\in\mathbb{R}^{26},
\end{aligned}
\label{eq:edge-input}
\end{equation}
where $d_{ij}$ denotes the minimum Euclidean distance between sampled points on the two-dimensional nuclear boundaries of nuclei $i$ and $j$ obtained from HoVer-NeXt, measured in micrometres. The eight-dimensional Gaussian radial basis
encoding $\boldsymbol{\rho}(d_{ij})$ captures proximity
across multiple physical scales spanning $0$--$40\,\mu$m.
The binary indicator $\mathbb{1}[t_i\neq t_j]$ identifies cross-compartment relations, while the learned 16-dimensional embedding $\mathbf{E}_{c_i,c_j}$ distinguishes ordered pairs of nuclear classes.

Node-level composition features summarise local cell-type abundance, whereas typed edges preserve pair-specific physical distances, nuclear-class relations, and tissue context. These edges characterise the spatial organisation of cells without implying direct biological communication. Message passing operates within individual windows, with cross-window information integrated only through slide-level aggregation.

\subsection{Hierarchical Graph Learning and Prediction}
\label{sec:methods-prediction}

Given the tissue-aware cellular graphs, we learn
slide-level representations through hierarchical graph
encoding. Each 26-dimensional nuclear feature vector
is standardised using training-fold statistics and
projected into a 96-dimensional latent space.
Three edge-aware message-passing layers integrate
neighbouring nuclear representations with their
typed spatial relations:
\begin{equation}
\begin{aligned}
\mathbf{m}_i^{(\ell)}
&=
\frac{
\sum_{j\in\mathcal{N}^{\mathrm{in}}_i}
\phi_\ell(
\mathbf{h}_j^{(\ell)},
\mathbf{h}_i^{(\ell)},
\mathbf{a}_{ji})
}{
\max(1,|\mathcal{N}^{\mathrm{in}}_i|)
},\\
\mathbf{h}_i^{(\ell+1)}
&=
\Psi_\ell(
\mathbf{h}_i^{(\ell)},
\mathbf{m}_i^{(\ell)}
),
\end{aligned}
\label{eq:message-passing}
\end{equation}
where $\phi_\ell$ learns relation-aware messages and
$\Psi_\ell$ applies residual updates and normalisation.
Gated Jumping Knowledge~\cite{xu2018representation}
combines representations across graph depths to capture multiple neighbourhood scales.

A two-stage attention mechanism first aggregates nuclear representations within each window and then pools window embeddings into a slide-level representation $\mathbf{s}$. This hierarchy preserves local cellular relationships before whole-slide aggregation, without modelling spatial connections between windows. For MSI prediction only, we use auxiliary phenotype supervision to encourage the slide representation to capture lymphocytic infiltration and mucinous differentiation, histological features associated with MSI-H~\cite{greenson2003phenotype,jenkins2007pathology}. An auxiliary head estimates lymphocyte--epithelial proximity and mucin-associated tissue content from $\mathbf{s}$ as measurable proxies for these features. The predicted phenotypes are concatenated with $\mathbf{s}$ for classification, while their measured counterparts provide auxiliary Smooth L1 supervision during training. The training objective for MSI combines weighted binary cross-entropy with a phenotype loss weighted by 0.3.

\section{Experiments}
\label{sec:experiments}

\begin{table*}[!t]
\centering
\small
\setlength{\tabcolsep}{3.6pt}
\renewcommand{\arraystretch}{1.04}

\caption{
\textbf{Main results.} \textbf{MSI prediction on internal and two independent external cohorts.}
All trained methods share identical five-fold TCGA partitions, with neural checkpoints selected by best-epoch AUROC. Baseline implementations follow original publications and public code where available.
External evaluation uses the corresponding TCGA-trained models on CPTAC-COAD and SurGen~\cite{myles2025surgen} without further fitting.
Results are mean $\pm$ standard deviation across five folds. IDaRS uses released weights and yields a single estimate. Bold indicates the highest average per column.
MSAI-Path-style and SNA+GBM are adapted, not exact reproductions.
}

\label{tab:results-main-comparison}

\small
\setlength{\tabcolsep}{2.5pt}
\renewcommand{\arraystretch}{0.95}

\begin{tabular}{@{}lcccccc@{}}
\toprule
& \multicolumn{4}{c}{TCGA-COAD}
& CPTAC-COAD & SurGen \\
\cmidrule(lr){2-5}
\cmidrule(lr){6-6}
\cmidrule(lr){7-7}
Method & AUROC & AUPRC & BalAcc & F1 & AUROC & AUROC \\
\midrule

UNI2-h + ABMIL~\cite{mahmoodlab2025uni2,ilse2018attention}
& \bms{0.9091}{0.0408}
& \ms{0.6972}{0.0669}
& \ms{0.7492}{0.0478}
& \ms{0.6128}{0.0780}
& \ms{0.7808}{0.0752}
& \bms{0.8511}{0.0197} \\

\rowcolor{gray!14}
\textbf{\model (ours)}
& \ms{0.9061}{0.0509}
& \ms{0.7460}{0.1301}
& \bms{0.7810}{0.0844}
& \bms{0.6264}{0.1394}
& \bms{0.8238}{0.0258}
& \ms{0.8495}{0.0188} \\

Virchow2 + ABMIL~\cite{zimmermann2024virchow2,ilse2018attention}
& \ms{0.9030}{0.0237}
& \bms{0.7744}{0.0696}
& \ms{0.7535}{0.1117}
& \ms{0.5738}{0.1483}
& \ms{0.8171}{0.0984}
& \ms{0.8319}{0.0166} \\

WiKG~\cite{li2024dynamic}
& \ms{0.8979}{0.0148}
& \ms{0.7177}{0.0433}
& \ms{0.6773}{0.1001}
& \ms{0.4701}{0.2043}
& \ms{0.7774}{0.0602}
& \ms{0.8302}{0.0290} \\

IDaRS (released)~\cite{bilal2021development}
& $0.8933$
& $0.7388$
& $0.7229$
& $0.6061$
& $0.7289$
& $0.7731$ \\

CONCH v1 + ABMIL~\cite{lu2024visual,ilse2018attention}
& \ms{0.8929}{0.0203}
& \ms{0.6680}{0.0684}
& \ms{0.7188}{0.0767}
& \ms{0.5652}{0.1250}
& \ms{0.7221}{0.0772}
& \ms{0.8170}{0.0415} \\

SlideGraph$\infty$~\cite{dawood2026confounding}
& \ms{0.8903}{0.0322}
& \ms{0.7069}{0.0810}
& \ms{0.7438}{0.0610}
& \ms{0.4351}{0.0726}
& \ms{0.6431}{0.0948}
& \ms{0.8286}{0.0311} \\

Wagner Transformer~\cite{wagner2023transformer}
& \ms{0.8686}{0.0234}
& \ms{0.6544}{0.1094}
& \ms{0.7781}{0.0544}
& \ms{0.5939}{0.1136}
& \ms{0.7577}{0.0299}
& \ms{0.8371}{0.0111} \\

Two-phenotype LR
& \ms{0.8297}{0.0353}
& \ms{0.5888}{0.1181}
& \ms{0.6376}{0.0542}
& \ms{0.4071}{0.1278}
& \ms{0.6685}{0.0022}
& \ms{0.7405}{0.0029} \\

Shen GCN2~\cite{shen2022graph}
& \ms{0.8259}{0.0602}
& \ms{0.5412}{0.1205}
& \ms{0.7064}{0.0424}
& \ms{0.4628}{0.1009}
& \ms{0.6817}{0.0712}
& \ms{0.8001}{0.0154} \\

Cellular features + LR
& \ms{0.8030}{0.0526}
& \ms{0.4577}{0.1118}
& \ms{0.7499}{0.0313}
& \ms{0.4706}{0.0738}
& \ms{0.7720}{0.0414}
& \ms{0.7911}{0.0500} \\

Cellular features + GBM
& \ms{0.7640}{0.0439}
& \ms{0.5232}{0.0886}
& \ms{0.7134}{0.0340}
& \ms{0.4434}{0.0912}
& \ms{0.6411}{0.1164}
& \ms{0.8056}{0.0261} \\

SNA + GBM~\cite{zamanitajeddin2024social}
& \ms{0.7743}{0.0493}
& \ms{0.5462}{0.1010}
& \ms{0.7168}{0.0509}
& \ms{0.4982}{0.0844}
& \ms{0.6035}{0.0228}
& \ms{0.7042}{0.0248} \\

MSAI-Path-style~\cite{baumann2025msai}
& \ms{0.7634}{0.0754}
& \ms{0.4050}{0.1938}
& \ms{0.7097}{0.0712}
& \ms{0.4510}{0.1449}
& \ms{0.6594}{0.0104}
& \ms{0.7295}{0.0151} \\

TPC-GNN~\cite{zhang2024tpcgnn}
& \ms{0.7147}{0.0700}
& \ms{0.4166}{0.1167}
& \ms{0.6389}{0.0460}
& \ms{0.3601}{0.0545}
& \ms{0.5595}{0.0653}
& \ms{0.6025}{0.0320} \\

Ding SPGNN~\cite{ding2022spatially}
& \ms{0.6229}{0.0827}
& \ms{0.2278}{0.0330}
& \ms{0.5746}{0.0535}
& \ms{0.2933}{0.0795}
& \ms{0.5418}{0.0656}
& \ms{0.5141}{0.0300} \\

\bottomrule
\end{tabular}
\end{table*}

\subsection{Experimental Setup}
\label{sec:experimental-setup}

\paragraph{Cohorts and prediction tasks.}
We evaluated \model\ across three colorectal cancer cohorts and three molecular biomarkers: MSI, BRAF V600E, and KRAS mutation status. TCGA-COAD was used for model development and internal evaluation, while CPTAC-COAD and SurGen~\cite{myles2025surgen} serve as independent out-of-distribution (OOD) cohorts. Table~\ref{tab:cohort_composition} summarises the biomarker-specific sample sizes and class prevalence. For MSI prediction, MSI-L cases were grouped with MSS. The phenotype analyses additionally include 414 TCGA slides with valid nuclear outputs, five of which are excluded from predictive evaluation due to graph-construction failure.

\begin{table}[!t]
\centering
\caption{
\textbf{Cohort composition across three molecular biomarkers.}
TCGA-COAD is used for training and internal evaluation,
while CPTAC-COAD and SurGen are independent out-of-distribution
(OOD) cohorts. Counts represent biomarker-specific eligible
H\&E slides. Prevalence (Prev.) denotes the percentage of
positive cases.
}
\label{tab:cohort_composition}

\setlength{\tabcolsep}{2pt}
\renewcommand{\arraystretch}{1.2}

\resizebox{\columnwidth}{!}{%
\begin{tabular}{*{14}{c}}
\toprule
& &
\multicolumn{4}{c}{MSI} &
\multicolumn{4}{c}{BRAF V600E} &
\multicolumn{4}{c}{KRAS} \\
\cmidrule(lr){3-6}
\cmidrule(lr){7-10}
\cmidrule(lr){11-14}
Split & Cohort
& MSI-H & MSS & Total & Prev.
& Pos. & Neg. & Total & Prev.
& Mut. & WT & Total & Prev. \\
\midrule
Train & TCGA-COAD
& 66 & 343 & 409 & 16.1\%
& 43 & 313 & 356 & 12.1\%
& 159 & 206 & 365 & 43.6\% \\
\midrule
\multirow{2}{*}{OOD}
& CPTAC-COAD
& 19 & 53 & 72 & 26.4\%
& 13 & 97 & 110 & 11.8\%
& 44 & 66 & 110 & 40.0\% \\
& SurGen
& 82 & 431 & 513 & 16.0\%
& 95 & 380 & 475 & 20.0\%
& 208 & 309 & 517 & 40.2\% \\
\bottomrule
\end{tabular}%
}
\end{table}

\paragraph{Training and evaluation.}
We used five fixed, patient-disjoint TCGA folds shared across locally trained methods. For the main comparisons, neural checkpoints are selected by the highest AUROC on the held-out fold, and internal metrics are reported on that same fold. These internal estimates are therefore subject to checkpoint-selection optimism. The selected TCGA models were transferred to CPTAC-COAD and SurGen without further fitting. %Supplementary Material additionally reports outer-fold evaluation with checkpoint selection performed on an inner validation split. 
We reported mean and standard deviation across five folds internally and five transferred models externally. External standard deviations describe variation between trained models, rather than uncertainty arising from patient sampling.

\paragraph{Metrics and baselines.}
\textbf{AUROC }is the primary evaluation metric, complemented by \textbf{AUPRC} under class imbalance. \textbf{Balanced accuracy} and \textbf{F1} are computed at a decision threshold of 0.5, without cohort-specific threshold tuning. We compare against visual multiple-instance learning, patch- and cell-graph models, and explicit pathological feature baselines. Except for the released IDaRS model, comparisons use locally trained implementations rather than published results. The MSAI-Path-style baseline uses six image-derived variables without clinical covariates, while SNA+GBM combines cellular network statistics with gradient boosting; neither constitutes an exact reproduction of its original study. Performance comparisons are descriptive, without formal tests of statistical superiority or equivalence.

\paragraph{Upstream measurement validation.}
The tissue classification probe was trained without MSI labels and independently evaluated on CRC-VAL-HE-7K before application to the study cohorts. It achieves an overall accuracy of 0.9726 and balanced accuracy of 0.9601, with recalls of 0.9959 for tumour epithelium and 1.000 for normal mucosa. No normal mucosa tiles are misclassified as tumour. These results support the reliability of upstream tissue measurements on the reference benchmark.

\subsection{MSI Prediction Performance}
\label{sec:results-performance}

On TCGA-COAD, \model\ achieves an AUROC of $0.9061\pm0.0509$, comparable to UNI2-h+ABMIL ($0.9091$) and leading the evaluated graph baselines. It also achieves the highest observed balanced accuracy ($0.7810$) and F1 ($0.6264$), while Virchow2+ABMIL leads in AUPRC.

On CPTAC-COAD, \model\ attains the highest observed AUROC ($0.8238\pm0.0258$), narrowly exceeding Virchow2+ABMIL ($0.8171$), although this difference does not establish statistical superiority. Performance remains competitive on SurGen ($0.8495\pm0.0188$). 
Together, results demonstrate \model\ achieves competitive discrimination across independent cohorts using explicit cellular and spatial representations rather than latent visual embeddings.

\subsection{Generalisation Across Molecular Biomarkers}
\label{sec:results-cross-biomarker}

To examine whether explicit cellular microenvironments
support molecular prediction beyond MSI, we extend our
evaluation to BRAF V600E and KRAS mutation status.
We retain the nucleus-resolved cellular representation
and graph-learning framework, training separate models
for each biomarker on TCGA-COAD. The resulting models
are transferred to CPTAC-COAD and SurGen without
further fitting. Table~\ref{tab:results-braf-kras}
summarises performance across all three cohorts.

\begin{table*}[t]
\centering
\caption{
\textbf{Cross-biomarker evaluation.}
BRAF V600E and KRAS models were trained separately using
the same explicit cellular representation.
For each biomarker, locally trained methods share the
same five-fold TCGA partitions and best-epoch selection
protocol. External evaluation uses the corresponding
TCGA-trained checkpoints without further fitting.
Results are mean $\pm$ standard deviation across five
folds.
Bold indicates the highest observed mean per column.
}
\label{tab:results-braf-kras}

\small
\setlength{\tabcolsep}{2pt}
\renewcommand{\arraystretch}{0.94}

\begin{adjustbox}{max width=\textwidth,center}
\begin{tabular}{@{}lcccccc@{}}
\toprule
& \multicolumn{2}{c}{TCGA-COAD}
& \multicolumn{2}{c}{CPTAC-COAD}
& \multicolumn{2}{c}{SurGen} \\
\cmidrule(lr){2-3}
\cmidrule(lr){4-5}
\cmidrule(lr){6-7}
Method
& BRAF V600E & KRAS
& BRAF V600E & KRAS
& BRAF V600E & KRAS \\
\midrule

UNI2-h + ABMIL~\cite{mahmoodlab2025uni2,ilse2018attention}
& \ms{0.8650}{0.0432}
& \ms{0.6249}{0.0716}
& \ms{0.6572}{0.0779}
& \ms{0.5816}{0.0602}
& \bms{0.8440}{0.0111}
& \ms{0.6336}{0.0284} \\

\rowcolor{gray!14}
\textbf{\model (ours)}
& \bms{0.8944}{0.0660}
& \bms{0.6506}{0.0281}
& \bms{0.7080}{0.0736}
& \bms{0.6054}{0.0180}
& \ms{0.7796}{0.0492}
& \ms{0.6316}{0.0146} \\

SlideGraph$\infty$~\cite{dawood2026confounding}
& \ms{0.8525}{0.0810}
& \ms{0.5725}{0.0744}
& \ms{0.6315}{0.0702}
& \ms{0.5385}{0.0788}
& \ms{0.7628}{0.0582}
& \ms{0.6340}{0.0266} \\

Cellular features + LR
& \ms{0.8487}{0.0623}
& \ms{0.5794}{0.0230}
& \ms{0.6939}{0.0485}
& \ms{0.5657}{0.0132}
& \ms{0.7386}{0.0463}
& \ms{0.5678}{0.0164} \\

Virchow2 + ABMIL~\cite{zimmermann2024virchow2,ilse2018attention}
& \ms{0.8379}{0.0957}
& \ms{0.5724}{0.0282}
& \ms{0.6281}{0.0551}
& \ms{0.5072}{0.0605}
& \ms{0.7690}{0.0691}
& \ms{0.5627}{0.0374} \\

WiKG~\cite{li2024dynamic}
& \ms{0.8347}{0.0306}
& \ms{0.5938}{0.0384}
& \ms{0.6558}{0.0538}
& \ms{0.6026}{0.0617}
& \ms{0.8024}{0.0199}
& \ms{0.6256}{0.0098} \\

Wagner Transformer~\cite{wagner2023transformer}
& \ms{0.8123}{0.0616}
& \ms{0.5896}{0.0348}
& \ms{0.6474}{0.0334}
& \ms{0.5830}{0.0781}
& \ms{0.7914}{0.0273}
& \bms{0.6441}{0.0253} \\

Cellular features + GBM
& \ms{0.8064}{0.0664}
& \ms{0.5617}{0.0606}
& \ms{0.5997}{0.1480}
& \ms{0.4689}{0.0688}
& \ms{0.7433}{0.0228}
& \ms{0.5277}{0.0259} \\

CONCH v1 + ABMIL~\cite{lu2024visual,ilse2018attention}
& \ms{0.7988}{0.0263}
& \ms{0.5496}{0.0495}
& \ms{0.5990}{0.0955}
& \ms{0.4550}{0.0289}
& \ms{0.7727}{0.0535}
& \ms{0.6027}{0.0445} \\

MSAI-Path-style~\cite{baumann2025msai}
& \ms{0.7797}{0.0701}
& \ms{0.5572}{0.0205}
& \ms{0.4700}{0.0113}
& \ms{0.5918}{0.0035}
& \ms{0.6901}{0.0110}
& \ms{0.5518}{0.0131} \\

Shen GCN2~\cite{shen2022graph}
& \ms{0.7736}{0.0746}
& \ms{0.5780}{0.0503}
& \ms{0.6793}{0.0362}
& \ms{0.5041}{0.0787}
& \ms{0.7196}{0.0246}
& \ms{0.5235}{0.0785} \\

SNA + GBM~\cite{zamanitajeddin2024social}
& \ms{0.7377}{0.0631}
& \ms{0.5288}{0.0519}
& \ms{0.6539}{0.0338}
& \ms{0.5031}{0.0604}
& \ms{0.6895}{0.0184}
& \ms{0.5412}{0.0133} \\

TPC-GNN~\cite{zhang2024tpcgnn}
& \ms{0.7340}{0.0579}
& \ms{0.5896}{0.0364}
& \ms{0.5121}{0.1145}
& \ms{0.5027}{0.0502}
& \ms{0.5452}{0.0297}
& \ms{0.5277}{0.0251} \\

Ding SPGNN~\cite{ding2022spatially}
& \ms{0.5562}{0.0803}
& \ms{0.5086}{0.0243}
& \ms{0.4825}{0.0633}
& \ms{0.5060}{0.0504}
& \ms{0.5093}{0.0194}
& \ms{0.5002}{0.0205} \\

\bottomrule
\end{tabular}
\end{adjustbox}
\end{table*}

For BRAF V600E prediction, \model achieves the
highest AUROC among the evaluated methods
on both TCGA-COAD ($0.8944\pm0.0660$) and
CPTAC-COAD ($0.7080\pm0.0736$).
On SurGen, it achieves $0.7796\pm0.0492$, below
UNI2-h+ABMIL ($0.8440$) and WiKG ($0.8024$).
These results demonstrate that explicit cellular
representations remain competitive for a second
biomarker, although performance varies
substantially across external cohorts.

KRAS prediction is more challenging across all evaluated architectures. \model achieves the highest internal AUROC ($0.6506\pm0.0281$), with external AUROCs of $0.6054\pm0.0180$ on CPTAC-COAD and
$0.6316\pm0.0146$ on SurGen. Its external performance is comparable to several visual baselines, but no method achieves consistently strong discrimination.
Together, these experiments demonstrate the applicability of the explicit cellular representation beyond MSI, while revealing substantial biomarker- and cohort-dependent variation in predictive performance.

\subsection{Ablation Study for MSI Prediction}
\label{sec:results-ablation}

Removing tissue-compartment features produces the largest single-component AUROC decrease, from 0.9061 to 0.8744 (Table~\ref{tab:results-component-ablation}). Jointly removing tissue features and boundary distance yields 0.8667; additionally replacing tumor-guided sampling with whole-tissue sampling lowers it to 0.8476. Removing auxiliary phenotype supervision yields 0.8819, while disabling message passing yields 0.8931. The latter retains precomputed neighborhood-composition features and therefore remains spatially informed. These results suggest that tissue context and explicit local measurements account for a substantial portion of predictive performance, with a smaller additional gain from learned neighbor aggregation.

\begin{table}[t]
\centering
\caption{
\textbf{Ablation study for MSI prediction.}
Five-fold mean AUROC under best-epoch evaluation.
$\Delta$ denotes the change from the full model.
Reduced type/composition jointly modifies both feature groups.
}
\label{tab:results-component-ablation}
\footnotesize
\setlength{\tabcolsep}{3pt}
\renewcommand{\arraystretch}{1.08}

\begin{tabularx}{\columnwidth}{@{}c@{\hspace{2pt}}Xrr@{}}
\toprule
& \textbf{Configuration} &
\textbf{AUROC} &
\textbf{$\Delta$} \\
\midrule

\rowcolor{gray!12}
& \textbf{Full model}
& \textbf{0.9061} & -- \\
\midrule

\multirow{5}{*}{\rotatebox[origin=c]{90}{\textit{Individual}}}
& w/o tumour-boundary distance
& 0.9005 & $-0.0056$ \\

& w/o GNN message passing
& 0.8931 & $-0.0130$ \\

& Reduced cell-type and local-composition features
& 0.8926 & $-0.0135$ \\

& w/o auxiliary phenotype loss
& 0.8819 & $-0.0242$ \\

& w/o tissue-compartment node features
& 0.8744 & $-0.0317$ \\

\midrule
% 3 rows but 5 text lines (two rows wrap), so span 5
\multirow{5}{*}{\rotatebox[origin=c]{90}{\textit{Joint}}}
& Reduced cell-type and local-composition features\newline
+ w/o message passing
& 0.8873 & $-0.0188$ \\

& w/o tissue features and tumour-boundary distance
& 0.8667 & $-0.0394$ \\

& w/o tissue features and boundary distance\newline
+ whole-tissue sampling
& 0.8476 & $-0.0585$ \\

\bottomrule
\end{tabularx}
\end{table}

\subsection{Interpretability Analysis}
\label{sec:explanation-audit}

\begin{figure*}[!t]
\centering
\includegraphics[width=0.85\textwidth]{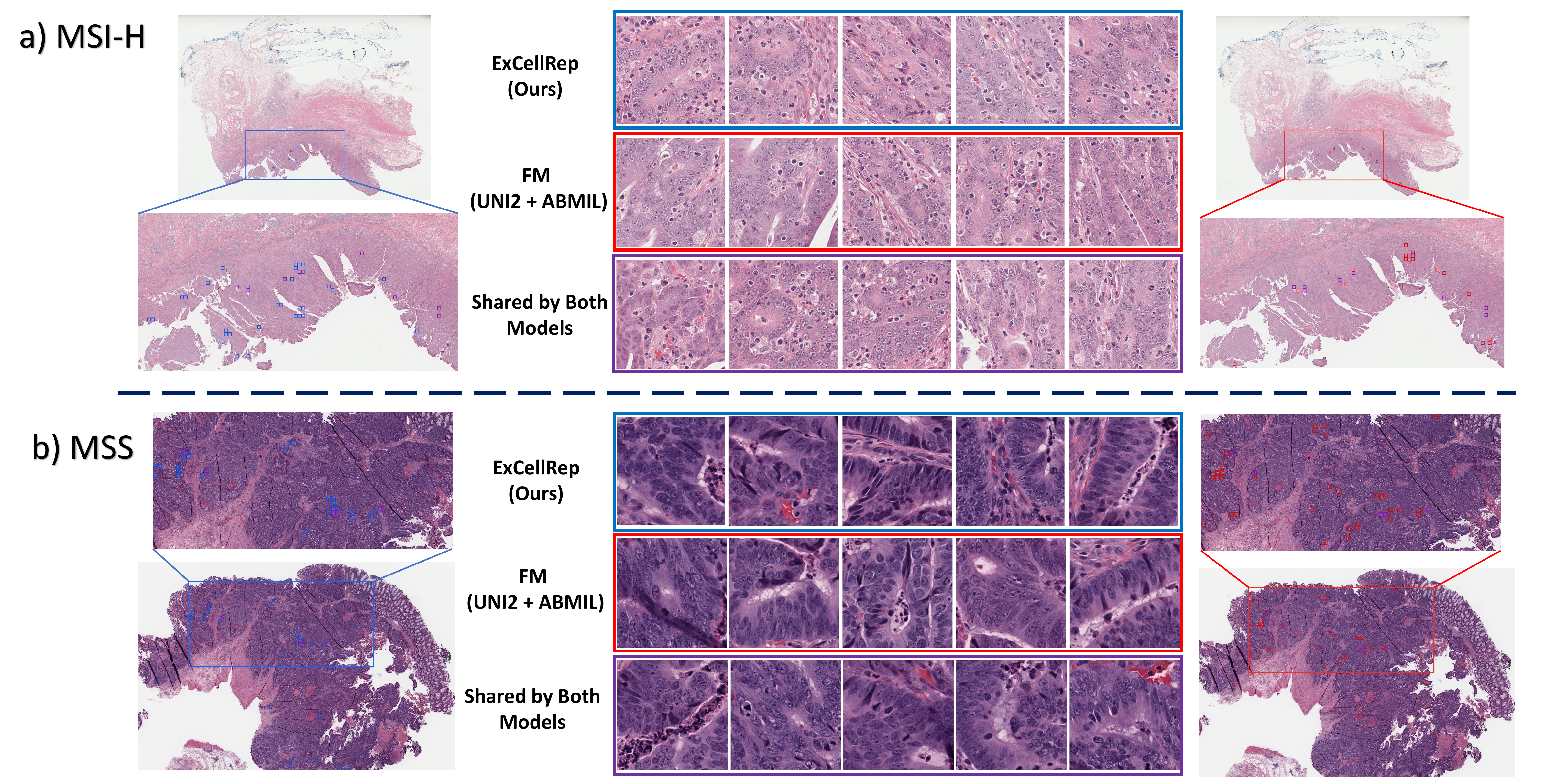}
\caption{
\textbf{Cross-model localisation of predictive evidence
in whole-slide images.}
\textbf{(a)} MSI-H and \textbf{(b)} MSS examples.
\model ranks patches using aggregated positive
nucleus-level Grad$\times$Input attributions, whereas
UNI2-h + ABMIL uses patch attention weights.
For each model, the top 10\% of patches are selected
within the same analysis region.
Blue, red, and purple borders indicate patches
selected exclusively by \model, exclusively
by FM-MIL, or by both models, respectively.
Five illustrative patches from each selection
category are shown.
The two models exhibit limited spatial agreement
despite analysing the same histological slides.
Across all slides, the top-10\% sets share 14\% of patches on average (p < 0.001).}
\label{fig:cross-model-attribution}
\end{figure*}

We first compare the evidence highlighted by
\model\ and a strong foundation-model baseline,
UNI2-h + ABMIL, on the same whole-slide images.
For UNI2-h + ABMIL, patch importance is given by
ABMIL attention weights. For \model, we compute
Grad$\times$Input attributions at the nucleus level
and aggregate positive scores to the patch level,
allowing both models to be compared on a shared
patch-based view of the slide.

Figure~\ref{fig:cross-model-attribution} shows limited overlap between the regions ranked highest by \model\ and UNI2-h + ABMIL in one MSI-H and one MSS slide. This suggests that the two models may rely on different histological regions for prediction. Beyond localisation, \model\ enables targeted interventions on cell types and spatial organisation to test their effects on predictions.

To examine whether these spatial differences reflect model-specific predictive evidence, we perform reciprocal removal of the top-10\% patches selected by each model, using matched random removal as a control (Table~\ref{tab:cross-model-removal}). 
All interventions are compared against matched controls in logit space. We report excess logit loss (control minus intervention) for reciprocal region removal, and signed, control-adjusted MSI-H logit shifts (intervention minus control) for cellular and spatial perturbations.

Removing FM-selected regions substantially affects UNI2-h+ABMIL but has negligible impact on \model. Conversely, removing \model-selected regions significantly affects \model while producing only a small response in FM-MIL. These findings provide functional evidence that
the two models rely on distinct histological regions,
beyond differences in attribution visualisation. Because attention weights and positive Grad×Input attributions represent different quantities, their spatial agreement is descriptive rather than a direct comparison of equivalent explanations.

\begin{table}[!t]
\centering

\caption{
\textbf{Reciprocal evidence removal.}
Excess logit loss after removing model-selected top-10\% patches, relative to matched random patch removal (control minus intervention). Larger values indicate greater loss of predictive evidence.
}

\label{tab:cross-model-removal}
\footnotesize
\setlength{\tabcolsep}{4pt}
\renewcommand{\arraystretch}{1.12}
\begin{tabular}{@{}lcc@{}}
\toprule
\textbf{Removed patches}
& \textbf{FM-MIL}
& \textbf{\model} \\
\midrule
FM Top-10\%
& $\mathbf{1.256}$ ($p<0.001$)
& $0.001$ ($p=0.360$) \\
\model Top-10\%
& $0.014$ ($p=0.061$)
& $\mathbf{0.334}$ ($p<0.001$) \\
\bottomrule
\end{tabular}
\end{table}

\begin{figure*}[!t]
\centering
\includegraphics[width=0.93\textwidth]{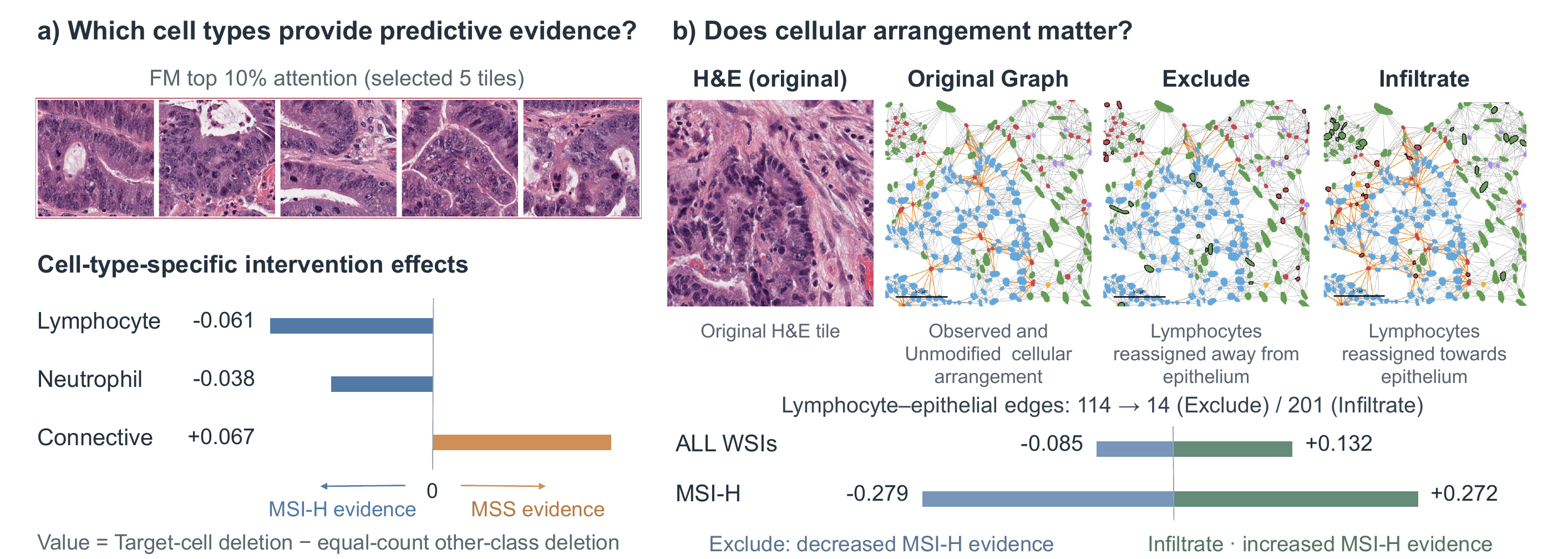}
\caption{
\textbf{From attribution to intervention: interrogating cellular and spatial evidence.}
\textbf{(a)} Cell-type-specific effects within FM top-10\% attention regions. 
Bars show median control-adjusted MSI-H logit shifts (target-cell removal minus equal-count other-class removal). Negative values indicate a greater reduction in MSI-H logit relative to the control, while positive values indicate a relative increase. Five illustrative FM-attended patches are shown.
\textbf{(b)} Composition-preserving spatial counterfactuals. Lymphocyte and connective-cell identities are exchanged at fixed nuclear positions to decrease (\emph{Exclude}) or increase (\emph{Infiltrate}) lymphocyte--epithelial proximity, preserving per-window cell counts. A high-response MSI-H ROI illustrates the spatial changes; cohort-level bars show signed MSI-H logit shifts relative to matched random swaps.
}
\label{fig:cellular-counterfactuals}
\end{figure*}

\paragraph{Cell-type-specific evidence and spatial counterfactuals.}
Reciprocal patch removal shows that FM-MIL and \model\ rely on different regions, but does not reveal which cellular signals drive the prediction within them. We therefore use the explicit cellular representation of \model\ to intervene directly on cell identities and spatial arrangement
(Fig.~\ref{fig:cellular-counterfactuals}). For cell type $c$, we define the relative intervention effect within FM-attended regions as
\begin{equation}
\Delta_{\mathrm{rel}}(c)=
\Delta_{\mathrm{target}}(c)-\Delta_{\mathrm{other}}(c),
\end{equation}
where $\Delta_{\mathrm{target}}(c)$ and $\Delta_{\mathrm{other}}(c)$ denote MSI-H logit shifts (post-removal minus original) following the removal of type-$c$ nuclei and an equal number of other-class nuclei from the same regions, respectively. Negative relative shifts indicate a greater reduction in MSI-H logit following target-cell removal.

Figure~\ref{fig:cellular-counterfactuals}a shows negative relative effects for lymphocytes and neutrophils ($\Delta_{\mathrm{rel}}=-0.061$ and $-0.038$), and a positive effect for connective nuclei ($\Delta_{\mathrm{rel}}=+0.067$; all $p<0.001$). Thus, even within regions highlighted by a strong visual foundation model, \model\ exhibits distinct, oppositely signed responses to cell-type-specific removal relative to matched controls.

We then test whether \model\ depends only on cell counts or also on
cellular arrangement. In Fig.~\ref{fig:cellular-counterfactuals}b, we construct composition-preserving spatial counterfactuals by reassigning
lymphocyte identities away from epithelium (\emph{Exclude}) or toward
epithelium (\emph{Infiltrate}), while keeping per-window cell counts fixed.
In a representative ROI, lymphocyte--epithelial edges change from
$114\!\rightarrow\!14$ under \emph{Exclude} and
$114\!\rightarrow\!201$ under \emph{Infiltrate}. 
Across the cohort, \emph{Exclude} produces MSI-H logit shifts of $-0.085$ over all slides and $-0.279$ on MSI-H slides, whereas \emph{Infiltrate} yields $+0.132$ and $+0.272$, respectively.

\section{Discussion and Limitations}
\label{sec:discussion}

Our findings suggest that latent visual embeddings are not necessary for competitive molecular prediction at the prediction stage. Explicit cellular graphs performed on par with foundation-model pipelines internally and showed a smaller internal-to-external decrease on CPTAC-COAD, although whether explicit representations are systematically more robust to cohort shift requires evaluation on further cohorts. Performance also varied by biomarker: all methods struggled on KRAS prediction, consistent with its weaker histological phenotype, while the gap to UNI2-h on SurGen BRAF prediction may reflect morphological signal that our fixed feature set does not capture. The reciprocal removal experiments further indicate that explicit and latent models rely on largely distinct evidence, suggesting that the two could be complementary.

 Cell deletion measures effects relative to a matched deletion control, while spatial identity swaps jointly alter lymphocyte and connective-cell configurations. Sensitivity to lymphocyte–epithelial proximity may also partly reflect auxiliary supervision of that quantity. These experiments therefore demonstrate responses to controlled representation edits rather than isolated biological mechanisms.

Several limitations remain. Internal results are subject to checkpoint-selection optimism, and external standard deviations do not quantify patient-sampling uncertainty, particularly in the small CPTAC cohorts. The fixed cellular vocabulary excludes potentially informative properties such as chromatin texture, while upstream segmentation and classification errors may affect both prediction and interpretation. Tissue-probe validation on a reference benchmark does not establish measurement accuracy across all study cohorts. Window-based aggregation omits long-range tissue relationships, and the contribution of contour-based distances has not been isolated. BRAF performance may partly reflect associations with MSI; the present analysis does not establish predictive information independent of MSI status.

\section{Conclusion}
\label{sec:conclusion}

%We introduced \model, a tissue-aware cellular graph framework for molecular prediction from explicit nuclear and tissue measurements. It achieves competitive MSI performance across independent cohorts and extends to BRAF and KRAS prediction, challenging reliance on latent visual embeddings at the prediction stage.

%Beyond accuracy, reciprocal region removal reveals distinct predictive dependencies between \model\ and foundation-model MIL, cell-type perturbations expose opposing effects on predictions, and composition-preserving spatial counterfactuals demonstrate sensitivity to cellular type and cellular spatial organisation.

%Together, these findings position explicit cellular microenvironments as a biologically grounded alternative to latent visual representations, enabling direct tests of the cellular and spatial evidence underlying molecular predictions.

\model predicts molecular status from explicit nuclear and tissue measurements using a hierarchical cellular graph. It achieves competitive MSI discrimination on two external cohorts, with variable performance for BRAF and KRAS. Controlled graph perturbations demonstrate sensitivity to cellular identity and arrangement, subject to the constraints of the representation and auxiliary supervision. These findings support explicit cellular measurements as a useful basis for molecular prediction and targeted interrogation of model behaviour.
\label{main-text-end}

% One reference list serves both the main paper and the supplement.
% BibTeX reads citations from the entire .aux file, including later pages.
\clearpage
{
    \small
    \bibliographystyle{ieeenat_fullname}
    \bibliography{arxiv_refs}
}

% Start the supplement on a fresh page with its original S-numbering.
\clearpage
\setlength{\dbltextfloatsep}{\supplementdbltextfloatsep}
\setcounter{section}{0}
\setcounter{subsection}{0}
\setcounter{subsubsection}{0}
\setcounter{table}{0}
\setcounter{figure}{0}
\setcounter{equation}{0}
\renewcommand{\thesection}{S\arabic{section}}
\renewcommand{\thesubsection}{\thesection.\arabic{subsection}}
\renewcommand{\thesubsubsection}{\thesubsection.\arabic{subsubsection}}
\renewcommand{\thetable}{S\arabic{table}}
\renewcommand{\thefigure}{S\arabic{figure}}
\renewcommand{\theequation}{S\arabic{equation}}

% Distinct PDF destinations prevent supplementary links from jumping
% to the main paper's identically numbered sections, figures or tables.
\renewcommand{\theHsection}{supp.\arabic{section}}
\renewcommand{\theHsubsection}{\theHsection.\arabic{subsection}}
\renewcommand{\theHsubsubsection}{\theHsubsection.\arabic{subsubsection}}
\renewcommand{\theHtable}{supp.\arabic{table}}
\renewcommand{\theHfigure}{supp.\arabic{figure}}
\renewcommand{\theHequation}{supp.\arabic{equation}}

\maketitlesupplementary

\noindent This supplementary material accompanies the main paper. Section, table and figure numbers prefixed with ``S'' refer to this document; unprefixed numbers refer to the main paper. 
\begin{itemize}\setlength\itemsep{0pt}
\item \cref{sec:supp-cohorts}: cohorts, label definitions and patient-level splits.
\item \cref{sec:supp-selection}: MSI evaluation with inner-validation checkpoint selection.
\item \cref{sec:supp-implementation}: upstream nuclear and tissue measurements, edge encoding and auxiliary phenotype definitions.
\item \cref{sec:supp-baselines}: baseline implementations, adaptations, and explicit-feature and non-graph controls.
\item \cref{sec:graph_construction_sensitivity}: graph-construction rationale and sensitivity to the neighbour cap and distance threshold.
\item \cref{sec:cross_model_regions}: cross-model analysis of predictive regions.
\item \cref{sec:auxiliary_spatial}: effect of auxiliary supervision on spatial responses.
\item \cref{sec:implementation_details}: software, optimisation and hardware.
\end{itemize}

% ======================================================================
\section{Cohorts, Slide Inventory, and Data Splits}
\label{sec:supp-cohorts}

\subsection{Data Sources and Molecular Label Definitions}
\label{sec:supp-labels}

TCGA-COAD serves as the development cohort. CPTAC-COAD and SurGen
are used for external evaluation of the corresponding TCGA-trained
predictors, without refitting on either external cohort.
TCGA diagnostic H\&E whole-slide images (WSIs) were obtained from
the Genomic Data Commons
(GDC; \url{https://portal.gdc.cancer.gov/}).
MSI annotations were obtained from the TCGA PanCancer Atlas study
in cBioPortal
(\url{https://www.cbioportal.org/study/summary?id=coadread_tcga_pan_can_atlas_2018}),
restricting the analysis to COAD cases.
Mutation annotations were derived from the TCGA MC3 calls
(\url{https://gdc.cancer.gov/about-data/publications/pancanatlas}).
CPTAC images were obtained through the Imaging Data Commons
(\url{https://portal.imaging.datacommons.cancer.gov/}).
Molecular annotations were obtained from the cBioPortal
\texttt{coad\_cptac\_2019} study
(\url{https://www.cbioportal.org/study/summary?id=coad_cptac_2019}),
with additional GDC mutation records used to construct the KRAS
union labels.
SurGen images and molecular annotations were obtained from the
released dataset~\cite{myles2025surgen}, available through the
BioImage Archive under accession \texttt{S-BIAD1285}
(\url{https://doi.org/10.6019/S-BIAD1285}).
The task-specific label definitions are summarised in
Table~\ref{tab:supp-label-rules}.

\begin{table*}[t]
\centering
\small
\setlength{\tabcolsep}{4pt}
\renewcommand{\arraystretch}{1.13}
\caption{Operational definitions of the three prediction targets. Label
availability is assessed separately for each task. In SurGen, the endpoint
reported under MSI is predominantly mismatch-repair deficiency (dMMR),
with assay information retained rather than assumed to be identical to a
sequencing-derived MSI label.}
\label{tab:supp-label-rules}
\begin{tabularx}{\textwidth}{@{}p{1.55cm}YYY@{}}
\toprule
Cohort & MSI / MMR endpoint & BRAF V600E endpoint & KRAS endpoint \\
\midrule
TCGA-COAD
& Positive if the cBioPortal PanCancer Atlas MSIsensor score is $\geq10$.
If MSIsensor is unavailable, MANTIS $\geq0.4$ is used (eight annotation
records). Values below the applicable threshold are negative.
& Positive for a BRAF p.V600E mutation recorded in cBioPortal.
Negative cases require a sequenced sample with no recorded BRAF mutation.
Samples without sequencing data or carrying only non-V600E BRAF mutations
are excluded.
& Positive for any recorded nonsynonymous KRAS mutation, including seven
non-hotspot mutations in the annotation records. Negative cases require
a sequenced sample and no recorded KRAS mutation. \\
\addlinespace
CPTAC-COAD
& MSI-H is positive according to the MSI status in
\texttt{coad\_cptac\_2019}; an explicitly non-MSI-H status is negative.
& V600E is positive. The three documented non-V600E variants N581S, G466V
and R178* are assigned to the V600E-negative class.
& A union label is used: a mutation recorded in either cBioPortal or GDC
is sufficient for a positive label. Missing records alone do not establish
a negative result. \\
\addlinespace
SurGen
& SR386: dMMR is defined from MLH1/PMS2 immunohistochemical loss.
SR1482: positivity follows the reported four-protein MMR assessment or
PCR-based MSI-H result.
& Reported V600E, including low-level V600E, is positive; low-level calls
retain a separate flag. Non-V600E calls are V600E-negative.
& Any reported KRAS mutation is positive. Explicit wild-type results for
both exon 2 and exon 3 define the negative class. \\
\bottomrule
\end{tabularx}
\end{table*}

Missing or ambiguous
labels are excluded from the corresponding task rather than converted to
negative labels. Eligibility for one biomarker does not imply eligibility
for another. In particular, the external BRAF endpoint distinguishes
V600E from non-V600E, whereas the TCGA negative set is BRAF wild type.
Similarly, the SurGen KRAS-negative definition reflects the reported assay
coverage. These distinctions specify the targets used in the analyses and
the scope of cross-cohort comparisons.

% TODO(author): metadata/label_provenance.csv should record source accession,
% source version/date, sample-to-patient mapping, assay, raw call, final label,
% missing/ambiguous status, and whether the eight/seven records survive QC.
% Public data endpoints retained for provenance:
% https://portal.gdc.cancer.gov/
% https://www.cbioportal.org/study/summary?id=coad_cptac_2019
% https://portal.imaging.datacommons.cancer.gov/
% https://doi.org/10.6019/S-BIAD1285

\subsection{Inclusion Criteria, Quality Control, and Patient-Level Splits}
\label{sec:supp-inclusion}
\label{sec:supp-folds}

\paragraph{Slide eligibility and quality control.}
Predictive analyses require an available task-specific molecular label,
valid microns-per-pixel (MPP) metadata, usable nuclear contours, and
sufficient local graphs. Slides with missing or invalid MPP metadata are
excluded; physical scale is not imputed. No stain normalisation is applied
to the study slides. Slide eligibility requires at least 20 tumour-labelled
tissue tiles, 160 eligible nuclei, and four usable window graphs.

\paragraph{Task-specific inventories.}
Table~\ref{tab:supp-inventory} summarises the patients and slides included
in each predictive task. Molecular-label availability is assessed
separately for each task using the definitions in
Table~\ref{tab:supp-label-rules}.

\begin{table*}[t]
\centering
\small
\setlength{\tabcolsep}{6pt}
\renewcommand{\arraystretch}{1.08}
\caption{Task-specific inventories for predictive evaluation.
Patient counts are unique within each cohort and task.
Pos.\ and Neg.\ denote positive and negative slide counts according to
Table~\ref{tab:supp-label-rules}. Prevalence is the percentage of
positive slides.}
\label{tab:supp-inventory}
\begin{tabular}{@{}lllrrrrr@{}}
\toprule
Use & Cohort & Task & Patients & Slides & Pos. & Neg. & Prev. (\%) \\
\midrule
Train & TCGA-COAD & MSI
    & 409 & 409 & 66 & 343 & 16.1 \\
            &           & BRAF V600E
    & 356 & 356 & 43 & 313 & 12.1 \\
            &           & KRAS
    & 365 & 365 & 159 & 206 & 43.6 \\
\midrule
OOD & CPTAC-COAD & MSI
    & 48 & 72 & 19 & 53 & 26.4 \\
         &            & BRAF V600E
    & 62 & 110 & 13 & 97 & 11.8 \\
         &            & KRAS
    & 62 & 110 & 44 & 66 & 40.0 \\
\addlinespace
OOD & SurGen & MSI
    & 416 & 513 & 82 & 431 & 16.0 \\
         &        & BRAF V600E
    & 393 & 475 & 95 & 380 & 20.0 \\
         &        & KRAS
    & 418 & 517 & 208 & 309 & 40.2 \\
\bottomrule
\end{tabular}
\end{table*}

% AUTHOR CHECK (not typeset):
% Reconcile the pre-QC inventory and graph-exclusion counts against
% metadata/graph_exclusions.csv.
% The six tumour-tile exclusions reported in the Word source and the
% five exclusions implied by 414 phenotype slides versus 409 predictive
% slides may refer to different slide sets. Verify their membership
% before reporting a numerical graph-QC exclusion flow.

\paragraph{Patient-level fold construction.}
Internal evaluation uses five fixed, patient-disjoint TCGA folds.
All slides and derived graphs from a patient are assigned to the same
fold, and locally trained comparators use the same task-specific fold
assignments. Each retained TCGA patient contributes one slide to each
task for which they are included.
Table~\ref{tab:supp-folds} reports the fold inventories.
For each evaluation split, imputation, input standardisation, and
concept-target standardisation are fitted on the corresponding training
partition and applied unchanged to its evaluation partition.

\begin{table}[t]
\centering
\small
\setlength{\tabcolsep}{4.5pt}
\renewcommand{\arraystretch}{1.08}
\caption{Patient-disjoint TCGA fold inventories.
Fold identifiers are zero-based, and slide and patient counts coincide.
BRAF denotes BRAF V600E. Prevalence is the percentage of positive slides.}
\label{tab:supp-folds}
\begin{tabular}{@{}llrrrr@{}}
\toprule
Task & Fold & Slides & Patients & Pos. & Prev. (\%) \\
\midrule
MSI & 0   & 83  & 83  & 14 & 16.9 \\
    & 1   & 81  & 81  & 13 & 16.0 \\
    & 2   & 82  & 82  & 13 & 15.9 \\
    & 3   & 82  & 82  & 13 & 15.9 \\
    & 4   & 81  & 81  & 13 & 16.0 \\
    & All & 409 & 409 & 66 & 16.1 \\
\midrule
BRAF & 0   & 72  & 72  & 9  & 12.5 \\
     & 1   & 72  & 72  & 9  & 12.5 \\
     & 2   & 72  & 72  & 9  & 12.5 \\
     & 3   & 70  & 70  & 8  & 11.4 \\
     & 4   & 70  & 70  & 8  & 11.4 \\
     & All & 356 & 356 & 43 & 12.1 \\
\midrule

KRAS & 0   & 73  & 73  & 32  & 43.8 \\
     & 1   & 73  & 73  & 32  & 43.8 \\
     & 2   & 73  & 73  & 32  & 43.8 \\
     & 3   & 73  & 73  & 32  & 43.8 \\
     & 4   & 73  & 73  & 31  & 42.5 \\
     & All & 365 & 365 & 159 & 43.6 \\
\bottomrule
\end{tabular}
\end{table}

% AUTHOR CHECK (not typeset):
% Verify the recorded split algorithm and seed against
% metadata/split_assignments.csv. The manifest should identify cohort,
% task, patient_id, slide_id, outer_fold, and any inner-split assignments.
% Document checkpoint selection separately in Section S2.

\section{MSI Evaluation with Inner-Validation Checkpoint Selection}
\label{sec:supp-selection}

We re-evaluated MSI prediction using the same five outer TCGA folds and external cohorts as in the main analysis. Neural checkpoints were selected by AUROC on an inner validation subset held out from parameter fitting within each outer training fold. The selected checkpoints were evaluated on the corresponding outer test folds and transferred to CPTAC and SurGen without further fitting. MSI-H was treated as the positive class throughout. Results are reported as mean $\pm$ standard deviation across five outer test folds for TCGA and across five transferred models evaluated on each fixed external cohort. All performance metrics are calculated at the slide level, without
aggregating predictions across slides from the same patient.

Results for SNA+GBM, MSAI-Path-style and Two-phenotype LR are unchanged, as these methods do not select models on the outer test folds. As shown in Table~\ref{tab:msi_inner_selection}, ExCellRep remains competitive with the foundation-model baselines under inner-validation checkpoint selection, achieving the highest observed mean AUROC on CPTAC among locally fitted methods.

\begin{table*}[t]
    \centering
    \small
    \setlength{\tabcolsep}{9pt}
    \renewcommand{\arraystretch}{1.12}
    \caption{
    MSI AUROC under inner-validation checkpoint selection. Results are mean $\pm$ standard deviation. Bold indicates the highest mean among locally fitted methods.
    }
    \label{tab:msi_inner_selection}
\begin{tabular}{@{}lccc@{}}
    \toprule
    \textbf{Method}
    & \textbf{TCGA-COAD}
    & \textbf{CPTAC-COAD}
    & \textbf{SurGen} \\
    \midrule

    UNI2-h + ABMIL~\cite{ilse2018attention,mahmoodlab2025uni2}
    & $\mathbf{0.8764 \pm 0.0335}$
    & $0.8054 \pm 0.0860$
    & $\mathbf{0.8451 \pm 0.0252}$ \\

    \rowcolor{gray!15}
    \model (ours)
    & $0.8708 \pm 0.0712$
    & $\mathbf{0.8078 \pm 0.0525}$
    & $0.8305 \pm 0.0165$ \\

    CONCH v1 + ABMIL~\cite{ilse2018attention,lu2024visual}
    & $0.8620 \pm 0.0479$
    & $0.7188 \pm 0.0668$
    & $0.8028 \pm 0.0370$ \\

    WiKG~\cite{li2024dynamic}
    & $0.8609 \pm 0.0314$
    & $0.7677 \pm 0.0582$
    & $0.8232 \pm 0.0174$ \\

    SlideGraph$\infty$~\cite{dawood2026confounding}
    & $0.8581 \pm 0.0524$
    & $0.6231 \pm 0.0774$
    & $0.7866 \pm 0.0378$ \\

    Virchow2 + ABMIL~\cite{ilse2018attention,zimmermann2024virchow2}
    & $0.8569 \pm 0.0307$
    & $0.7993 \pm 0.0922$
    & $0.8279 \pm 0.0131$ \\

    Wagner Transformer~\cite{wagner2023transformer}
    & $0.8476 \pm 0.0380$
    & $0.7375 \pm 0.0642$
    & $0.8151 \pm 0.0196$ \\

    Two-phenotype LR
    & $0.8297 \pm 0.0353$
    & $0.6685 \pm 0.0022$
    & $0.7405 \pm 0.0029$ \\

    SNA + GBM~\cite{zamanitajeddin2024social}
    & $0.7743 \pm 0.0493$
    & $0.6035 \pm 0.0228$
    & $0.7042 \pm 0.0248$ \\

    MSAI-Path-style~\cite{baumann2025msai}
    & $0.7634 \pm 0.0754$
    & $0.6594 \pm 0.0104$
    & $0.7295 \pm 0.0151$ \\

    Shen GCN2~\cite{shen2022graph}
    & $0.7471 \pm 0.0247$
    & $0.6536 \pm 0.0865$
    & $0.7961 \pm 0.0175$ \\

    TPC-GNN~\cite{zhang2024tpcgnn}
    & $0.5977 \pm 0.1004$
    & $0.5553 \pm 0.0653$
    & $0.5898 \pm 0.0876$ \\

    Ding SPGNN~\cite{ding2022spatially}
    & $0.4942 \pm 0.0955$
    & $0.5251 \pm 0.0559$
    & $0.5514 \pm 0.0645$ \\

    \bottomrule
\end{tabular}
\end{table*}
%======================================================================
\section{Explicit Representation and Model Implementation}
\label{sec:supp-implementation}

\subsection{Upstream Nuclear and Tissue Measurements}
\label{sec:supp-upstream}

\paragraph{Nuclear instances.}
We use HoVer-NeXt-Large~\cite{baumann2024hovernext} with the released
\texttt{lizard\_convnextv2\_large} weights, trained on Lizard-Mitosis.
The weight archive is available at
\url{https://doi.org/10.5281/zenodo.10635618}.
The model provides nuclear contours, centroids and seven predicted
categories, ordered as neutrophil, epithelial, lymphocyte, plasma cell,
eosinophil, connective tissue cell and mitotic nucleus. The pretrained
nuclear model is used as a fixed measurement stage. Its outputs describe
segmented nuclei, rather than complete cell membranes or
immunophenotypically validated cell subtypes.

\paragraph{Tissue compartments.}
Following foreground masking with Otsu's method,
each WSI is tiled into non-overlapping $112\times112~\suppum^2$ regions
using its physical resolution; tiles are resized to $224\times224$ pixels.
A frozen UNI2-h encoder~\cite{chen2024towards,mahmoodlab2025uni2} produces
tile features, which are $L_2$-normalised before a logistic-regression
tissue probe. The probe is trained on NCT-CRC-HE-100K-NONORM~\cite{kather2018crcdata,kather2019predicting}, and fixed before application to the study cohorts. Molecular labels
from the study cohorts are not used to fit the probe.

The nine tissue labels are adipose (ADI), background (BACK), debris (DEB), lymphocyte-rich tissue (LYM), mucinous tissue (MUC), smooth muscle (MUS), normal mucosa (NORM), stroma (STR) and tumour epithelium (TUM), in that order. Each nucleus receives the label of the tile containing its centroid. Coordinates from both measurement stages are registered to the WSI and converted to micrometres using slide-specific metadata. Only the resulting categorical and geometric measurements enter the molecular predictor; the UNI2-h embeddings are not propagated into its node features.

\begin{figure*}[t]
\centering
\suppFigure[width=0.85\textwidth]{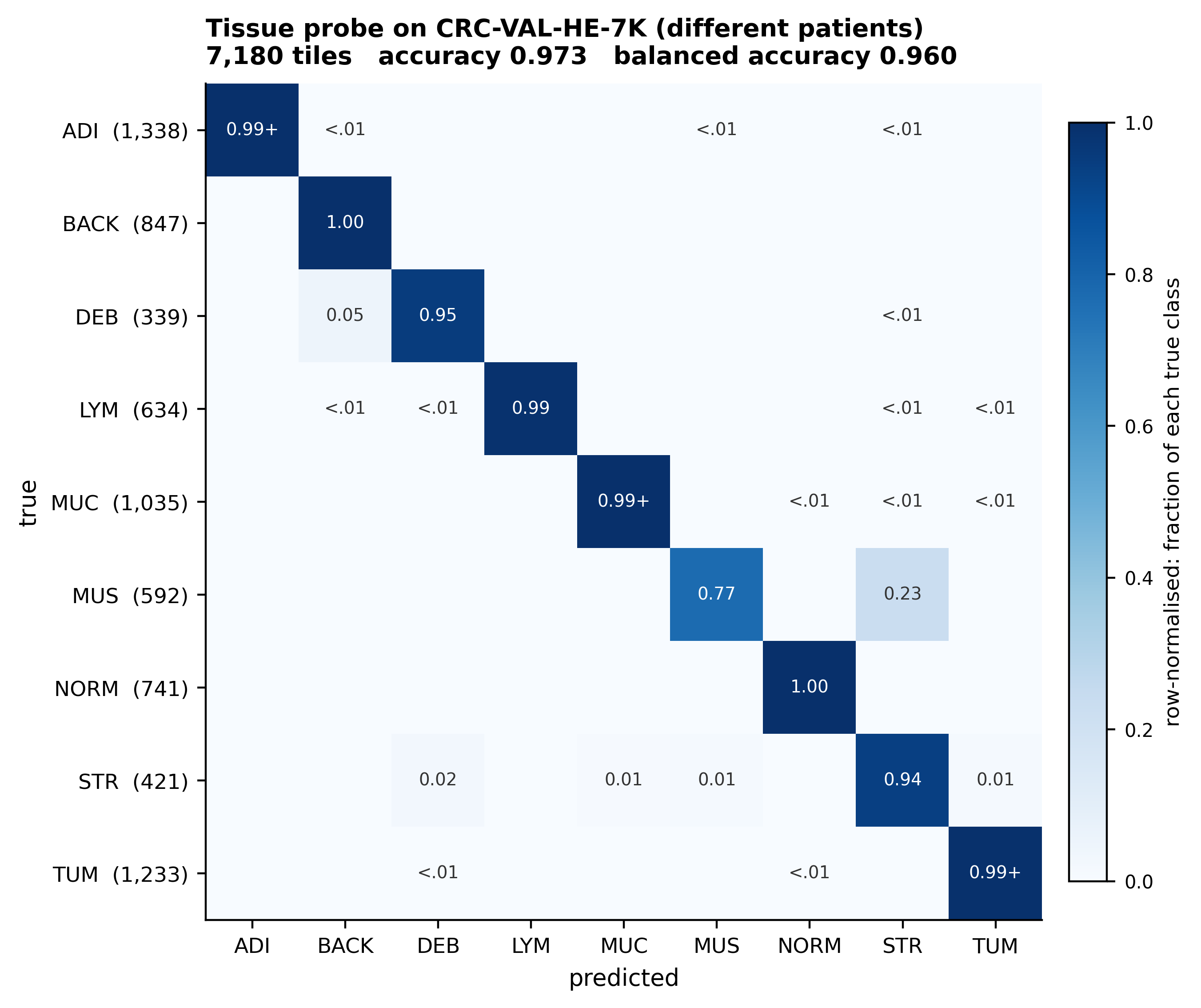}
\caption{Independent tissue-probe evaluation on CRC-VAL-HE-7K. Rows
denote reference classes and columns predicted classes. Fractions are
row-normalised; class sample counts are shown beside the row labels.}
\label{fig:supp-probe-confusion}
\end{figure*}

\paragraph{Independent tissue-probe evaluation.}
On the 7,180 CRC-VAL-HE-7K tiles from patients independent of the probe's
training set~\cite{kather2018crcdata}, accuracy is 0.9726 and balanced
accuracy is 0.9601 (Fig.~\ref{fig:supp-probe-confusion}). TUM recall is
0.9959 (1,228/1,233), and NORM recall is 1.0000 (741/741), with no
NORM-to-TUM errors. The largest reported confusion is MUS-to-STR,
affecting approximately 23\% of MUS tiles. This evaluation measures tissue
classification on the reference benchmark; it does not constitute
independent validation of nuclear labels in the study cohorts.

\begin{figure*}[t]
\centering
\suppFigure[width=0.96\textwidth,trim=0 0 0 50,clip]{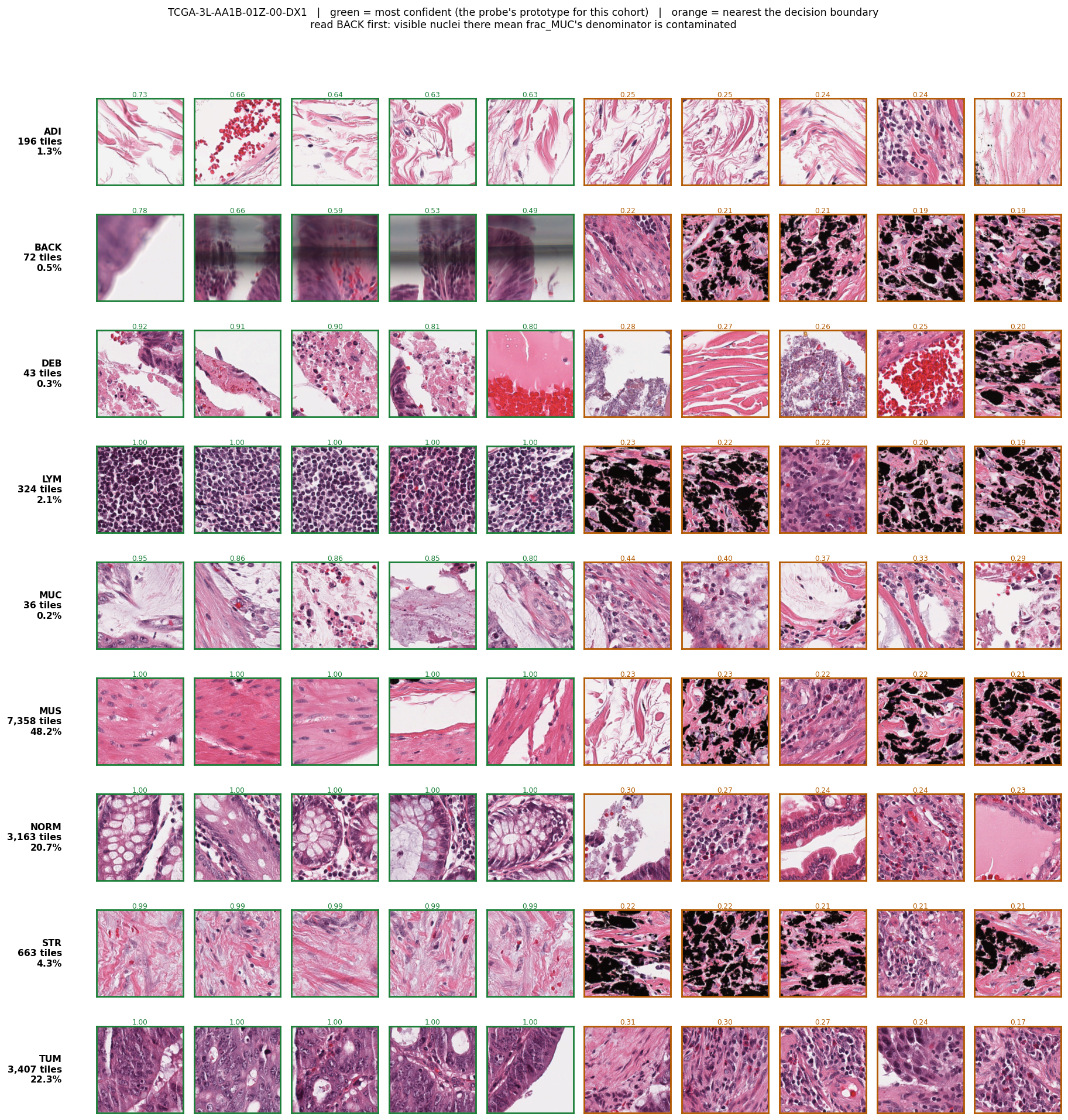}
\caption{Qualitative inspection of tissue predictions in a TCGA slide.
Each row represents one predicted tissue class and contains five
high-confidence patches (green) and five patches near the decision
boundary (orange). Scores and class-wise tile counts are displayed.
Mixed tissue and ambiguous patches illustrate uncertainty when the probe
is applied to study slides.}
\label{fig:supp-probe-qualitative}
\end{figure*}

\begin{figure*}[t]
\centering

\begin{minipage}{\textwidth}
\centering
\suppFigure[width=\linewidth]{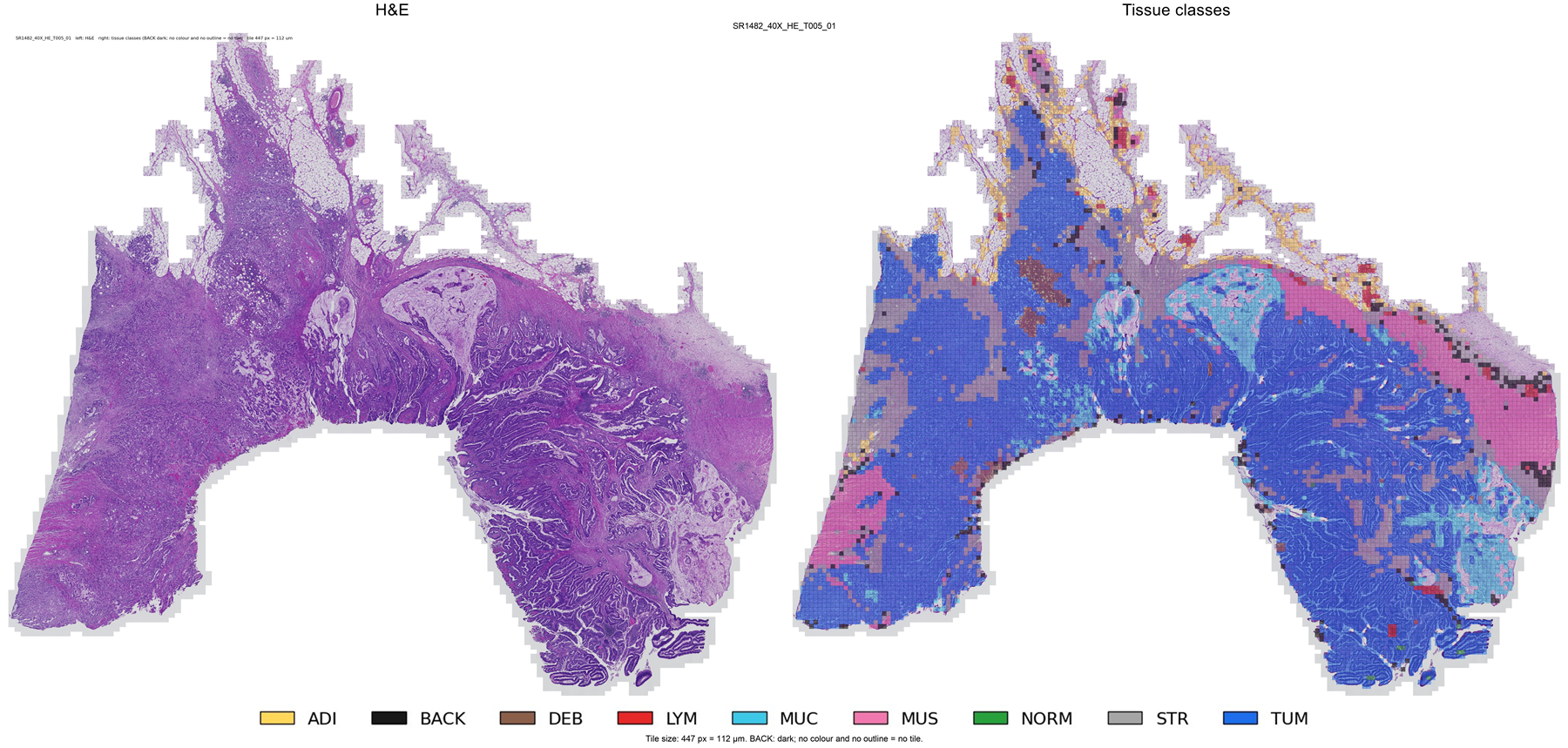}
\end{minipage}

\begin{minipage}{\textwidth}
\centering
\suppFigure[width=\linewidth]{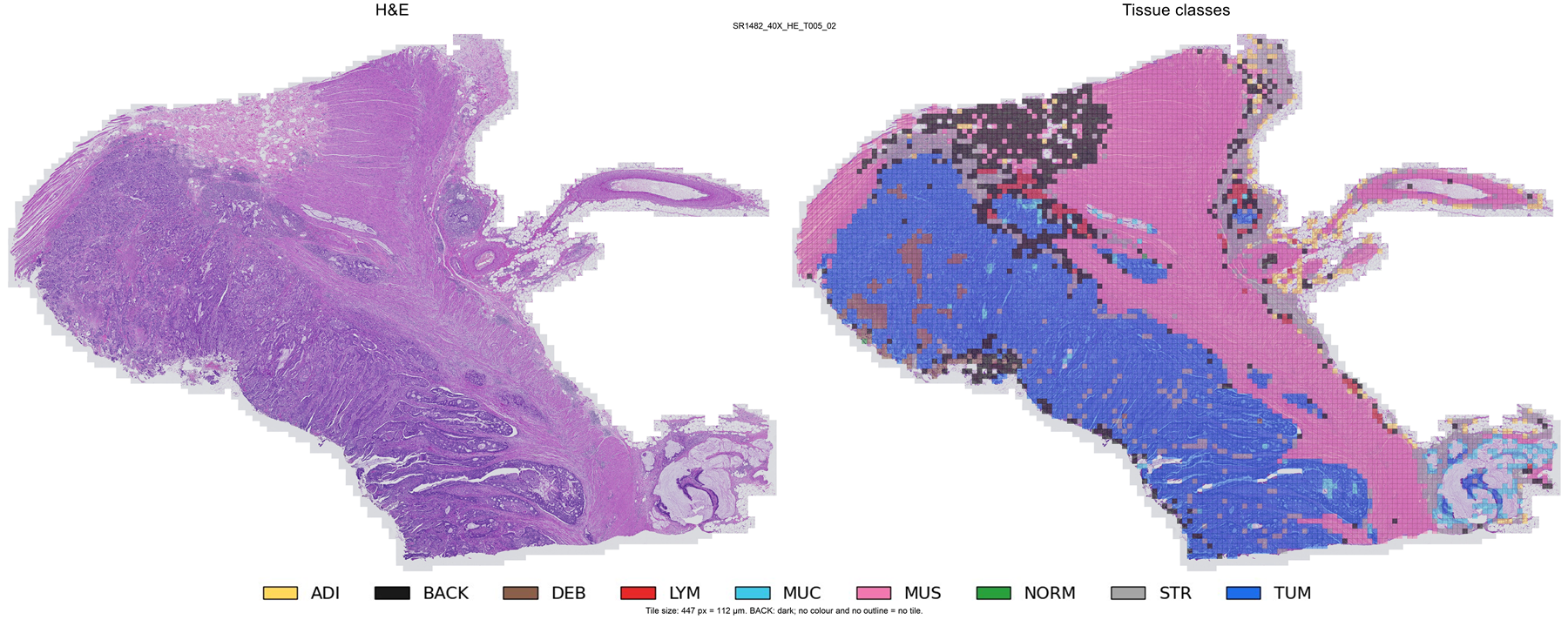}
\end{minipage}

\caption{Qualitative examples of upstream tissue-compartment predictions.
Each example pairs an H\&E image (left) with spatially registered,
tile-level tissue predictions (right).
Each tile covers $112\times112\,\mu\mathrm{m}^{2}$
($447\times447$ pixels at the native slide resolution).
Colours indicate the predicted tissue classes:
adipose tissue (ADI), background (BACK), debris (DEB),
lymphocytes (LYM), mucus (MUC), smooth muscle (MUS),
normal mucosa (NORM), stroma (STR), and tumour epithelium (TUM).
Dark tiles denote BACK; regions without a coloured overlay or tile
outline were not tiled.}
\label{fig:supp-upstream-examples}
\end{figure*}

\paragraph{Consistency and qualitative inspection.}
An aggregate comparison of tissue and nuclear predictions across
approximately $3.04\times10^8$ nuclei provides a complementary
consistency check. Epithelial nuclei account for 72.4\% of nuclei in TUM
and 42.3\% in NORM; lymphocytes account for 77.5\% in LYM; connective
tissue nuclei account for 57.1\% in STR and 74.2\% in MUS. Figure~\ref{fig:supp-probe-qualitative}
illustrates high-confidence and ambiguous tissue assignments; some
BACK-labelled regions contain detectable nuclei.
Additional regions for visual inspection of the registered measurements
are shown in Fig.~\ref{fig:supp-upstream-examples}.

% TODO(author): Record the cohort/slide scope of the 3.04e8-nucleus summary.

\subsection{Edge Encoding}
\label{sec:supp-graphs}

Each directed edge $i\to j$ is encoded as
\begin{equation}
\begin{aligned}
\mathbf{a}_{ij}=\bigl[&\boldsymbol{\rho}(d_{ij}),\ d_{ij}/40,\\
&\suppInd[t_i\ne t_j],\ \mathbf{E}_{7c_i+c_j}\bigr]
\in\mathbb{R}^{26},
\end{aligned}
\label{eq:supp-edge-vector}
\end{equation}
where $d_{ij}$ is the minimum distance between sampled nuclear
contours. The eight fixed Gaussian responses are
\begin{equation}
\begin{aligned}
\rho_k(d)&=\exp\!\left[-\frac{(d-\mu_k)^2}{2\sigma^2}\right],
\qquad \sigma=4,\\
(\mu_1,\ldots,\mu_8)&=(0,3,6,10,15,22,30,40).
\end{aligned}
\label{eq:supp-rbf}
\end{equation}
Distances, centres, and $\sigma$ are expressed in micrometres.
The cross-compartment indicator equals one whenever the two tissue
classes differ.

For nuclear classes $c_i,c_j\in\{0,\ldots,6\}$, the index
$7c_i+c_j$ identifies one of 49 ordered source--target class pairs.
A trainable table $\mathbf{E}\in\mathbb{R}^{49\times16}$ maps each
pair to a 16-dimensional embedding. The resulting edge vector
combines ten deterministic channels with 16 learned relation channels
and is constructed during the predictor's forward pass.

Individual embedding coordinates have no prescribed physical meaning.
Spatial proximity in a two-dimensional section does not, by itself,
establish membrane contact or molecular communication.

\subsection{Auxiliary Phenotype Definitions}
\label{sec:supp-phenotypes}

For MSI only, two slide-level auxiliary targets are computed from
measured nuclear and tissue outputs, independently of graph-window
sampling. Their selection is motivated by the established associations
of MSI-H colorectal cancer with intraepithelial lymphocytic infiltration
and mucinous differentiation
\cite{alexander2001histopathological,greenson2009pathologic}.
We quantify related cellular and tissue characteristics through
lymphocyte--epithelial proximity and a nucleus-weighted
mucinous-compartment fraction. The use of these targets for auxiliary
supervision is further motivated by prior evidence that regression of
tumour-microenvironment signatures can improve histology-based MSI
prediction~\cite{elnahhas2024joint}.

\paragraph{Lymphocyte--epithelial proximity.}
Let $L_T$ and $E_T$ denote lymphocyte and epithelial nuclei assigned
to the original TUM compartment. We define
\begin{equation}
C_{\mathrm{LE}}=
\frac{1}{|E_T|}
\sum_{i\in L_T}\sum_{j\in E_T}
\suppInd[0\leq d_{ij}<5~\suppum],
\label{eq:supp-proximity}
\end{equation}
where $d_{ij}$ is the nuclear-boundary distance. This measures the
number of qualifying lymphocyte--epithelial pairs per epithelial
nucleus. Individual nuclei may contribute to multiple pairs, so
$C_{\mathrm{LE}}$ can exceed one.

\paragraph{Mucinous-compartment fraction.}
Let $N_{\mathrm{nuclei}}^t$ denote the number of nuclei assigned to
tissue class $t$. We define
\begin{equation}
C_{\mathrm{MUC}}=
\frac{N_{\mathrm{nuclei}}^{\mathrm{MUC}}}
{\sum_{t\in\mathcal{T}}N_{\mathrm{nuclei}}^t},
\label{eq:supp-mucin}
\end{equation}
where $\mathcal{T}$ contains all nine tissue classes, including BACK.
This is a nucleus-weighted compartment fraction, not an estimate
of extracellular mucin area.

% ======================================================================
\section{Baseline Implementations and Comparison Settings}
\label{sec:supp-baselines}

\subsection{Implementation Sources and Adaptations}
\label{sec:supp-baseline-sources}

This section documents the adapted and explicit-feature baselines whose
implementation choices are important for interpreting the comparisons.
Locally trained methods use the corresponding task-specific TCGA
partitions, and fitted models are transferred to the external cohorts
without refitting. MSAI-Path-style and SNA\,+\,GBM are adaptations of
published feature-based approaches; their results should be interpreted
for the implementations described here.

\paragraph{MSAI-Path-style.}
The published MSAI-Path model combines six image-derived variables with
three clinical covariates (age, sex and tumour location) in a logistic
regression~\cite{baumann2025msai}. Our reported comparator uses only the
six image-derived variables: \texttt{muc\_tum\_ratio},
\texttt{grade\_pred}, \texttt{n\_tls}, \texttt{iel\_ratio},
\texttt{neu\_full\_r20} and \texttt{fil\_full\_r20}.
The \texttt{image\_only} configuration supplies the reported results;
the \texttt{clinical\_only} and \texttt{full} outputs are not substituted
for this comparator.

The implementation replaces the upstream measurements with our
HoVer-NeXt nuclear outputs and UNI2-h tissue maps. It uses a
5-\suppum{} lymphocyte--epithelial proximity threshold for the IEL-related
proxy; a TLS-like connected cluster requires at least 50 nuclei with
15-\suppum{} connectivity. Graphs used for Katz centrality are capped at
4,000 nodes. Because tumour-grade labels are unavailable, the original
Gaussian-naive-Bayes grade classifier is replaced by the normalised
\texttt{ndeg\_25\_weight} descriptor. This substituted feature is a
network-derived proxy and should not be interpreted as an independently
validated tumour grade. These changes motivate the designation
\emph{MSAI-Path-style}.

The six measurements are already slide-level variables. The feature
pipeline applies the log transformations and 5th--95th percentile
normalisation used in the implementation, followed by median imputation,
standardisation and logistic regression with $C=1$,
\texttt{class\_weight=balanced}, and a maximum of 2,000 iterations.
No hyperparameter sweep is performed; the deterministic configuration is
fitted once for each fold.

% Exact source path from the Word notes: C2_MSAIPath/msaipath_msi.py
% TODO(author): Check the fitting scope of percentile normalisation, median
% imputation and scaling. Record all fitted transforms from each training
% partition in configs/baseline_selection.json; do not infer their scope.

\paragraph{SNA+GBM.}
Social-network descriptors are adapted from the public SI-MIL
implementation~\cite{kapse2024simil}, specifically
\texttt{extract\_sna\_features.py}. We use these descriptors alone as input to a gradient-boosting classifier. Nuclear coordinates are converted to micrometres and
partitioned into 400-\suppum{} windows, with 40--1,200 nuclei per window
and at most 400 windows per slide. Within each window, a $k=6$
nearest-neighbour graph is constructed and the configured 5\% outlier
removal is applied.

The \texttt{sna} feature setting describes four node statistics: degree,
clustering coefficient, closeness centrality and degree centrality.
For each statistic, the maximum, minimum, mean, standard deviation,
skewness and kurtosis are computed, giving 24 window-level features.
An alternative \texttt{full} setting adds cell-type-dependent features.
Slide features are the component-wise mean of the window descriptors,
ignoring undefined values (\texttt{nanmean}). The classifier is
\texttt{HistGradientBoostingClassifier} with at most 400 boosting
iterations, learning rate 0.05, maximum depth 3, at most 15 leaf nodes,
balanced class weights, and random state equal to the experiment seed
plus the fold identifier. Early stopping uses an internal subset of the
training fold and AUROC, with patience 30. Missing values are handled
natively by the classifier.

\subsection{Explicit-Feature and Non-Graph Controls}
\label{sec:supp-controls}

The controls below distinguish a small set of measured slide phenotypes
from aggregation of the full explicit nuclear representation. Both retain image-derived measurements
but omit learned message passing over the cell graph.

\paragraph{Two-phenotype logistic regression.}
This control uses exactly two whole-slide measurements:
\texttt{le\_per\_epi\_0\_5um\_TU} and \texttt{frac\_MUC}, corresponding
to Eqs.~\eqref{eq:supp-proximity} and~\eqref{eq:supp-mucin}. They are
computed directly from the upstream measurements and do not pass through
graph windows. A \texttt{StandardScaler} is fitted on the training fold,
followed by logistic regression with a maximum of 2,000 iterations and
no class weighting. The fitted scaler and classifier are reused for the
evaluation cohort. Unlike the MSI auxiliary head, this baseline receives
the measured phenotype values as its actual predictor inputs.

% Exact source path: v28/04_lr_metrics.py
% TODO(author): The Word notes describe 409 MSI and 356 BRAF/KRAS slides.
% KRAS is now confirmed as 365/159 in the main paper. Check the baseline's
% prediction manifest before claiming it used the updated 365-slide set;
% do not change an experiment's inclusion set by editing manuscript counts.

\paragraph{Cellular features with logistic regression or gradient boosting.}
These controls read the raw $n\times26$ node-feature matrices already
stored in the graph caches and aggregate them into a slide-level vector,
without constructing a new graph or performing learned message passing. Features are averaged within each window and then across windows, so each window contributes equally.

The logistic-regression pipeline uses median imputation, standardisation
and an $L_2$-regularised classifier with up to 20,000 iterations. The
inverse regularisation strength $C$ is selected from nine values spanning
$10^{-3}$ to $10$. The gradient-boosting control uses
\texttt{HistGradientBoostingClassifier} with 300 boosting iterations,
$L_2$ regularisation 1.0, no early stopping and random state 0. Its search
space is learning rate $\{0.03,0.1\}$ crossed with maximum depth
$\{2,3\}$; missing values are handled natively. Models are fitted on three training folds and selected by AUROC
on a separate inner fold, then evaluated on the outer test fold and external cohorts without refitting.

% Exact source path: v48_feat26/run.py
% TODO(author): configs/baseline_selection.json should identify the pooling
% recipe, feature dimension, complete C grid, tuning split and selection
% metric, final per-fold hyperparameters, and fit scope of preprocessing.
% Do not imply inner-only tuning without checking the executed experiments.

% ======================================================================
% Embedded bibliography keeps this deliverable to one .tex file and avoids
% undefined citation keys in an unavailable refs.bib. Existing keys from
% the original source are retained where applicable. To return to BibTeX,
% migrate these entries into refs.bib, replace this block with the original
% \bibliographystyle{ieeenat_fullname} / \bibliography{refs}, then run BibTeX.

\section{Graph Construction: Rationale and Sensitivity}
\label{sec:graph_construction_sensitivity}

\subsection{Rationale for Local Cellular Neighbourhoods}
\label{sec:local_neighbourhood_rationale}

Local cellular neighbourhoods represent cell composition and spatial proximity. Intraepithelial lymphocytic infiltration is an established histological correlate of MSI in colorectal cancer, providing a biological motivation for representing local epithelial--lymphocyte relationships~\cite{greenson2003phenotype}. Related CRC spatial analyses have described cellular neighbourhoods using ten-cell windows, including the central cell~\cite{schurch2020coordinated}, or ten nearest neighbours restricted to a $40\,\mu\mathrm{m}$ radius~\cite{su2025single}. These studies provide precedents for small local neighbourhoods and distance-based restrictions.

For each nucleus, we identify up to $k=12$ candidate neighbours by centroid proximity and retain candidate edges whose minimum distance between segmented nuclear boundaries does not exceed $\tau=40\,\mu\mathrm{m}$. The neighbour cap controls graph size, while the distance threshold excludes physically distant candidates in sparse regions. The $40\,\mu\mathrm{m}$ radius in Su et al.~\cite{su2025single} was defined using centre-to-centre distances, whereas our threshold applies to nuclear boundary distances; the two distance measures are therefore not directly equivalent.

\begin{figure}[t]
    \centering
    \includegraphics[width=0.9\linewidth]
    {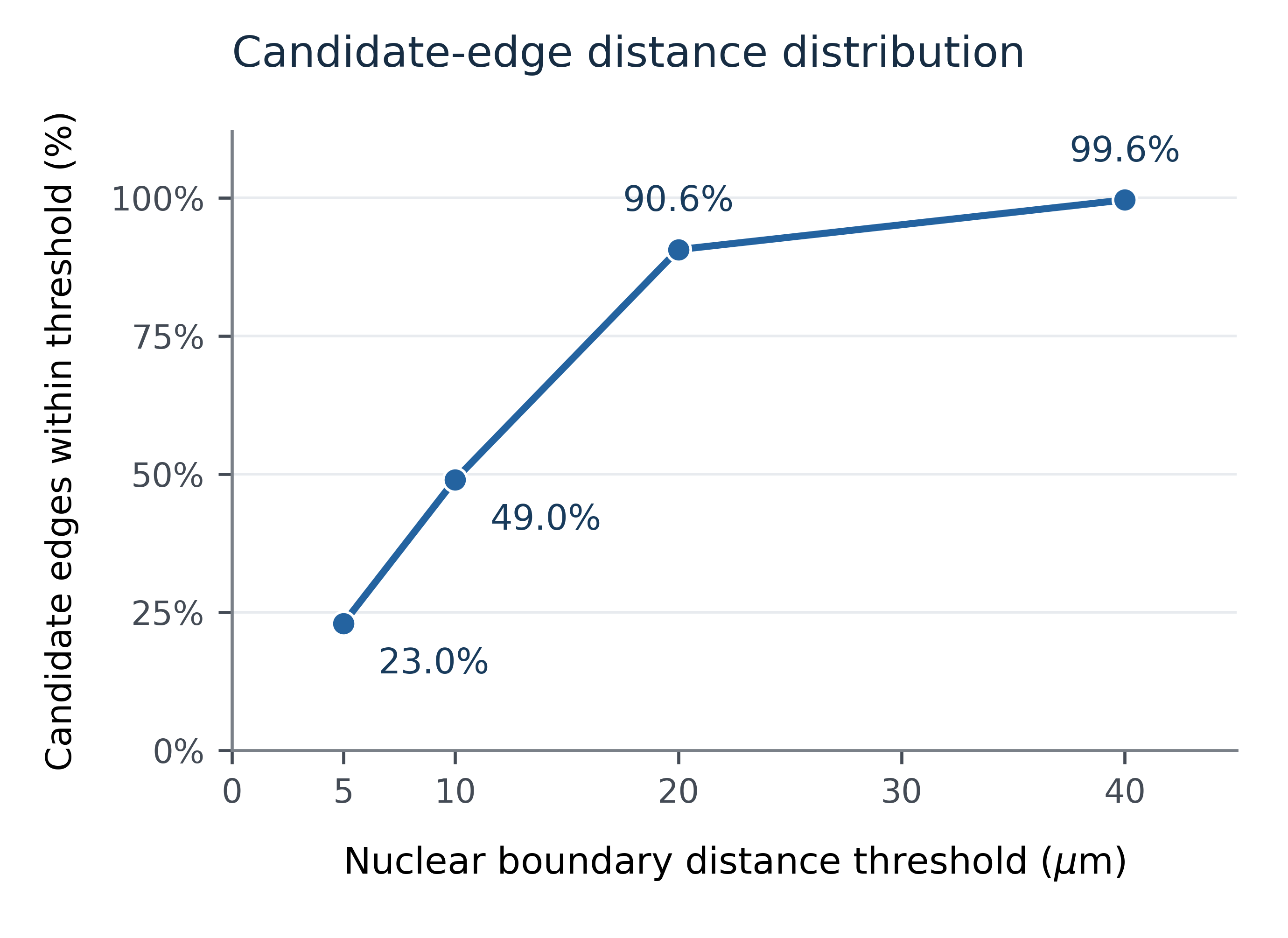}
    \caption{Candidate-edge distance distribution before
    distance filtering across 409 slides. Points indicate
    the proportions of candidate edges whose minimum
    nuclear boundary distance is within each threshold;
    connecting lines serve as visual guides.
    The default $40\,\mu\mathrm{m}$ cutoff retains
    99.6\% of candidate edges.}
    \label{fig:candidate_edge_distances}
\end{figure}

Across 409 slides, we examined approximately 1.31 billion candidate edges before distance filtering. As shown in Fig.~\ref{fig:candidate_edge_distances}, 23.0\%, 49.0\%, and 90.6\% of candidate edges have nuclear boundary distances of at most 5, 10, and $20\,\mu\mathrm{m}$, respectively. The default $40\,\mu\mathrm{m}$ threshold retains 99.6\% of candidates, excluding only approximately 0.4\%. Thus, most candidate edges already connect nuclei at short distances, while the default threshold removes a small proportion of more distant candidate pairs.

\subsection{Sensitivity to Neighbour Cap and Distance Threshold}
\label{sec:edge_parameter_sensitivity}

We assessed whether MSI prediction depends on the precise choice of graph connectivity parameters by retraining models with reduced neighbour caps and distance thresholds. With $\tau=40\,\mu\mathrm{m}$ fixed, we reduced $k$ from 12 to 8 and 4. With $k=12$ fixed, we reduced $\tau$ from $40\,\mu\mathrm{m}$ to 20 and $10\,\mu\mathrm{m}$. All configurations used the same three random seeds and five-fold partitions, with node features and other training settings unchanged. Checkpoint selection followed the same best-epoch protocol as the main analysis. An unmodified control run reproduced the reference AUROCs exactly for the same seeds and folds.

Table~\ref{tab:edge_parameter_sensitivity} reports mean paired AUROC differences from the default configuration. These changes substantially reduced graph connectivity while producing only small changes in predictive performance. Reducing $k$ to 4 decreased the number of edges per node from 11.95 to 4.00, while reducing $\tau$ to $10\,\mu\mathrm{m}$ decreased it to 5.88. The maximum absolute mean change in AUROC was 0.0011. These results indicate limited sensitivity of MSI predictive performance to the tested reductions in neighbour cap and distance threshold.

\begin{table}[t]
    \centering
    \small
    \setlength{\tabcolsep}{6pt}
    \renewcommand{\arraystretch}{1.08}
    \caption{Sensitivity to graph connectivity parameters.
    $\Delta$AUROC denotes the mean paired difference from
    the default configuration
    ($k=12$, $\tau=40\,\mu\mathrm{m}$), calculated using
    matched seeds and folds and averaged over three seeds
    and five folds. Negative values indicate lower AUROC
    than the matched default. The default configuration
    is shaded.}
    \label{tab:edge_parameter_sensitivity}
    \begin{tabular}{@{}cccc@{}}
        \toprule
        $k$
        & $\tau$ ($\mu$m)
        & Edges/node
        & $\Delta$AUROC \\
        \midrule
        \rowcolor{gray!15}
        12 & 40 & 11.95 & $0.0000$ \\
         8 & 40 &  7.99 & $-0.0011$ \\
         4 & 40 &  4.00 & $-0.0002$ \\
        12 & 20 & 10.87 & $-0.0006$ \\
        12 & 10 &  5.88 & $+0.0003$ \\
        \bottomrule
    \end{tabular}
\end{table}

\section{Cross-Model Analysis of Predictive Regions}
\label{sec:cross_model_regions}

\begin{figure*}[!t]
    \centering
    \includegraphics[width=\textwidth]{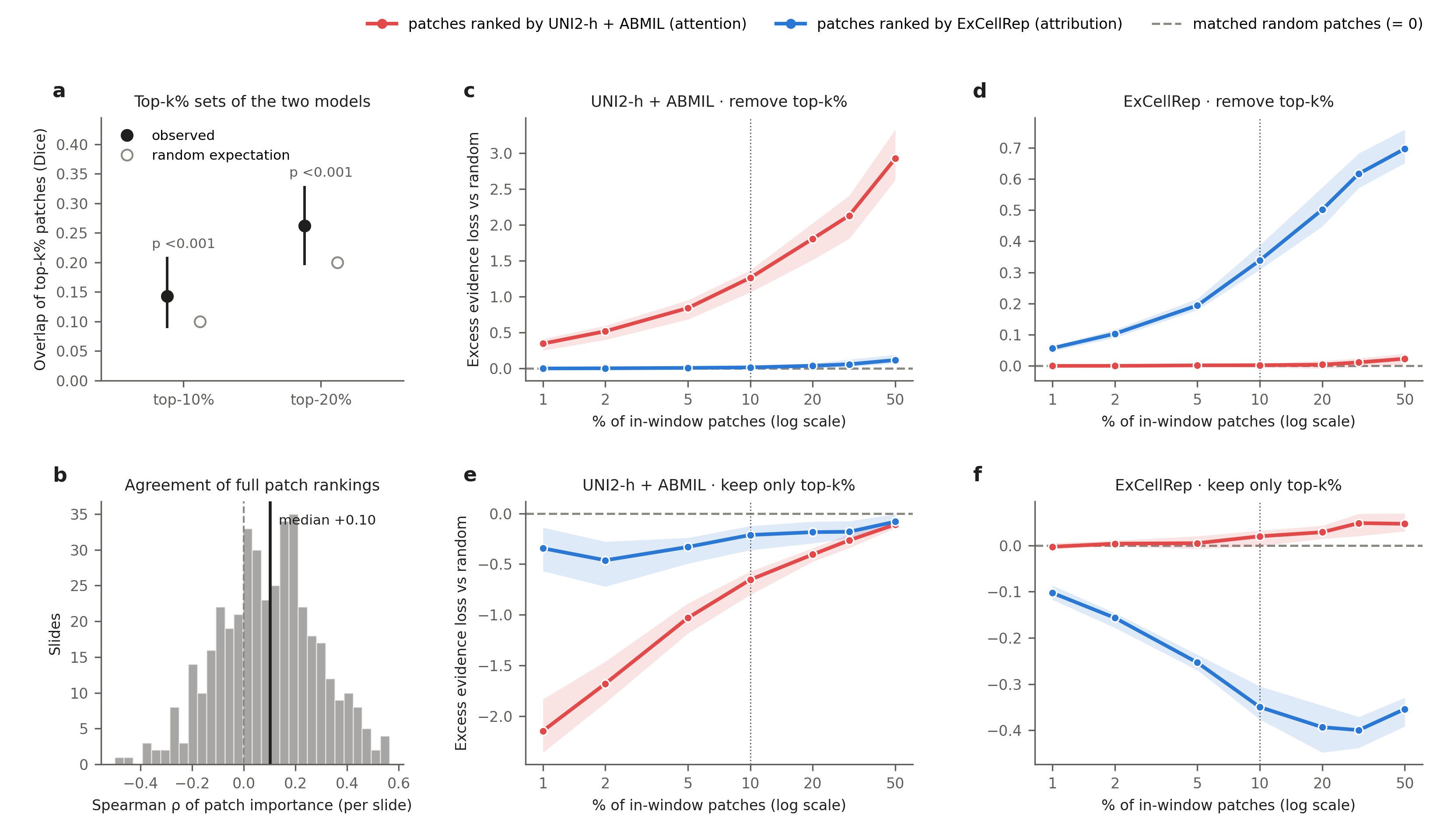}
\caption{
Cross-model agreement and regional predictive dependence across 409 slides.
(a) Dice overlap between the two models' top-10\% and top-20\% patch sets (filled points) versus the overlap expected for random sets of the same size (open points); $p$ values are from paired Wilcoxon signed-rank tests across slides.
(b) Within-slide Spearman correlations between the two models' patch rankings; the solid line marks the median.
(c,d) Removal and (e,f) retention of the top-$k$\% patches.
Red and blue denote rankings from UNI2-h+ABMIL and ExCellRep, respectively; panel titles identify the evaluated model.
Evidence loss is the decrease in logit margin toward the evaluated model's original prediction.
In (c--f), it is reported relative to matched random selection of the same number of patches: positive values indicate greater loss, and negative values indicate better preservation than random.
Horizontal dashed lines mark the random reference; vertical dotted lines mark $k=10\%$.
Horizontal axes use a logarithmic scale to distinguish small selection budgets, with ticks showing actual patch percentages.
Points in (a) show the average Dice overlap across slides, with error bars indicating the interquartile range. Lines in (c--f) show slide medians, with shaded bands indicating the 95\% bootstrap confidence interval of the median.
}
\label{fig:cross_model_regions}
\end{figure*}

We examined whether UNI2-h+ABMIL and ExCellRep prioritise the same spatial regions and depend on those regions in similar ways. The analysis included 409 slides, with both models evaluated over a common patch grid within the analysed windows. Patches were ranked using attention weights for UNI2-h+ABMIL and patch-level scores derived from nuclear attributions for ExCellRep. We quantified agreement using Dice overlap between the two models' top-ranked patch sets and the within-slide Spearman correlation between their complete patch rankings. The top-10\% and top-20\% sets had Dice overlaps of approximately 0.14 and 0.26, respectively, compared with random-selection expectations of 0.10 and 0.20 (Fig.~\ref{fig:cross_model_regions}a). Although the overlap exceeded random expectation, most selected patches differed between models. Agreement across the complete rankings was also weak, with a median Spearman correlation of approximately $+0.10$ and both positive and negative correlations across slides (Fig.~\ref{fig:cross_model_regions}b).

To test the predictive relevance of these rankings, we performed reciprocal patch-removal and patch-retention experiments over selection budgets ranging from 1\% to 50\%. For each ranking source, we either removed the top-$k$\% patches or retained only those patches, and evaluated the resulting predictions of both models. Each operation was compared with random selection of the same number of patches. The plotted excess evidence loss is the prediction-evidence loss under ranked selection minus that under the matched random control, measured in logit units. Positive values therefore indicate greater loss than the random control, whereas negative values indicate better preservation of evidence. Colours identify the model used to rank patches; panel titles identify the model whose predictions are evaluated.

The removal experiments revealed strong dependence on each model's
own prioritised regions (Fig.~S5c,d).
For UNI2-h+ABMIL, removing its own top-10\% patches produced an
excess evidence loss of approximately 1.26, compared with 0.014 when removing patches selected by ExCellRep. Conversely, removing ExCellRep's own top-10\% patches produced an excess loss of 0.334 in ExCellRep, whereas removing FM-selected patches produced little additional loss beyond random removal. This separation persisted across the evaluated budgets. At 50\% removal, the excess losses under each model's own ranking reached approximately 2.93 for UNI2-h+ABMIL and 0.70 for ExCellRep. Thus, within each evaluated model, its own ranking identified regions with substantially greater predictive influence than the other model's ranking.

The retention experiments provided complementary evidence (Fig.~\ref{fig:cross_model_regions}e,f). At the 10\% retention budget, UNI2-h+ABMIL showed an excess evidence loss of approximately $-0.65$ when retaining its own selected patches, compared with $-0.21$ when retaining ExCellRep-selected patches. Both selections preserved more FM evidence than random retention, but the advantage was larger for the FM's own ranking. For ExCellRep, retaining its own top-10\% patches yielded an excess loss of approximately $-0.35$, whereas retaining FM-selected patches offered little advantage over random retention. These comparisons indicate limited and asymmetric transfer of regional importance between the models; they measure preservation relative to random selection rather than recovery of the complete unmodified prediction.

Together, the spatial-agreement and perturbation analyses support partially shared but distinct regional dependencies. Each model's prioritised regions exert greater influence on its own predictions, and the differences in attention and attribution maps are accompanied by corresponding differences in predictive response. These findings motivate the subsequent cell-type and spatial interventions, which examine the cellular signals and arrangements contributing to these regional effects.

\section{Effect of Auxiliary Supervision on Spatial Responses}
\label{sec:auxiliary_spatial}

To assess the contribution of auxiliary supervision to spatial sensitivity, we compared the full model with a variant trained using the MSI classification loss alone. Results are reported for all 409 slides and separately for the MSI-H subset ($n=66$). For each slide and model, the relative intervention effect, denoted by $\delta$, is the MSI-H logit change under the targeted intervention minus the change under matched random swaps. A negative value therefore indicates a lower MSI-H logit than the random-swap control, whereas a positive value indicates a higher logit.

Table~\ref{tab:auxiliary_spatial} reports the cohort-level relative effects for both models. Across all slides, the full model exhibits a stronger negative Exclude response ($-0.085$ versus $-0.078$) and a stronger positive Infiltrate response ($+0.132$ versus $+0.122$). We quantify the relative difference in response magnitude using the model without auxiliary loss as the reference:
\begin{equation}
    A_{g,t} =
    \left(
    \frac{|E_{\mathrm{full},g,t}|}
         {|E_{\mathrm{cls},g,t}|}
    -1
    \right)\times 100\%,
\end{equation}
where $E_{m,g,t}$ denotes the cohort-level summary of $\delta$ for model $m$, slide group $g$, and intervention $t$, and $\mathrm{cls}$ denotes the model trained with classification loss alone. The full model's response magnitudes are approximately 9\% and 8\% larger for Exclude and Infiltrate across all slides, respectively. In the MSI-H subset, the corresponding differences are approximately 44\% and 8\%.

These results are consistent with an amplifying role for the auxiliary loss within ExCellRep. Across all slides, the model trained without auxiliary supervision retains approximately 92\% of the full model's response magnitude under both interventions. Negative Exclude and positive Infiltrate effects also remain evident in the MSI-H subset. Thus, auxiliary supervision may reinforce the magnitude of spatial responses, while substantial spatial sensitivity remains present under MSI classification supervision alone. The observed responses are therefore not solely imposed by the auxiliary objective.

\begin{table}[t]
    \centering
    \small
    \setlength{\tabcolsep}{3pt}
    \caption{Spatial responses with and without auxiliary supervision, reported for all slides and the MSI-H subset. Values are cohort-level relative effects in $\Delta$logit, measured against matched random swaps. Magnitude increases compare the absolute effect of the full model with that of the model without auxiliary loss, using the latter as the reference.}
    \label{tab:auxiliary_spatial}
    \begin{tabular}{@{}lccc@{}}
        \toprule
        Intervention
        & \shortstack{Full\\model}
        & \shortstack{Without\\auxiliary loss}
        & \shortstack{Magnitude increase\\vs.\ no aux.} \\
        \midrule
        \multicolumn{4}{@{}l}{All slides ($n=409$)} \\
        Exclude
        & $-0.085$ & $-0.078$ & $\approx 9\%$ \\
        Infiltrate
        & $+0.132$ & $+0.122$ & $\approx 8\%$ \\
        \midrule
        \multicolumn{4}{@{}l}{MSI-H slides ($n=66$)} \\
        Exclude
        & $-0.279$ & $-0.194$ & $\approx 44\%$ \\
        Infiltrate
        & $+0.272$ & $+0.251$ & $\approx 8\%$ \\
        \bottomrule
    \end{tabular}
\end{table}

\section{Software, Optimisation and Hardware}
\label{sec:implementation_details}

The pipeline was implemented in Python 3.10.20 using PyTorch 2.10.0 and PyTorch Geometric 2.7.0. Additional dependencies included NumPy 2.2.6, pandas 2.2.3, SciPy 1.15.3, scikit-learn 1.7.2, scikit-image 0.25.2 and OpenSlide-Python 1.4.3. Training and GPU-based processing were performed on an NVIDIA GeForce RTX 4070 Ti SUPER GPU with 16\,GB of GPU memory.

The default training configuration uses the AdamW optimiser with an initial learning rate of $3 \times 10^{-4}$ and weight decay of $10^{-2}$. The learning rate follows a cosine annealing schedule over 30 epochs. The batch size is four slides, the dropout rate is 0.2, and gradient norm clipping is applied with a maximum norm of 1.0.

\end{document}